\documentclass[pdflatex,sn-mathphys-num]{sn-jnl}
\usepackage{graphicx}%
\usepackage{multirow}%
\usepackage{amsmath,amssymb,amsfonts}%
\usepackage{amsthm}%
\usepackage{mathrsfs}%
\usepackage[title]{appendix}%
\usepackage{xcolor}%
\usepackage{textcomp}%
\usepackage{manyfoot}%
\usepackage{booktabs}%
\usepackage{listings}%
\usepackage{rotating}%
\usepackage{pdflscape}%
\usepackage{tabularx}
\usepackage{array}
\usepackage{makecell}
\usepackage{caption}
\usepackage{float}
\usepackage{tikz}
\usetikzlibrary{arrows.meta, positioning, fit, backgrounds, calc}
\DeclareMathOperator*{\argmax}{arg\,max}
\theoremstyle{thmstyleone}%
\theoremstyle{thmstyletwo}%
\theoremstyle{thmstylethree}%
\begin{document}
\title[Explainable Picture-Description Modeling for AD Detection]{Explainable Modeling of Picture Description Behavior with Vision--Language Alignment for Alzheimer's Detection}
\author*[1,2]{\fnm{Lukas} \sur{Mulzer}}\email{lukas.mulzer@fau.de}
\author[1]{\fnm{Tomás} \sur{Arias-Vergara}}\email{tomas.arias@fau.de}
\author[1]{\fnm{Andreas} \sur{Maier}}\email{andreas.maier@fau.de}
\author[2]{\fnm{Christian} \sur{Bergler}}\email{c.bergler@oth-aw.de}
\author*[1,3]{\fnm{Paula Andrea} \sur{Pérez-Toro}}\email{paula.andrea.perez@fau.de}
\affil[1]{\orgdiv{Pattern Recognition Lab}, \orgname{Friedrich-Alexander-Universität Erlangen-Nürnberg}, \city{Erlangen}, \country{Germany}}
\affil[2]{\orgdiv{Department of Electrical Engineering, Media and Computer Science}, \orgname{Ostbayerische Technische Hochschule Amberg-Weiden}, \city{Amberg}, \country{Germany}}
\affil[3]{\orgdiv{Chair for AI in Healthcare and Medicine}, \orgname{Technical University of Munich (TUM)},  \city{Munich},  \country{Germany}}
\abstract{
\textbf{Background:} Alzheimer's disease (AD) is a growing global health burden, yet established diagnostic pathways, which combine cognitive testing, neuroimaging, and fluid biomarkers, remain invasive, costly, or of limited accessibility. Picture-description speech offers a low-cost, non-invasive window onto early cognitive and linguistic change, but the high-performing models applied to it are typically opaque, limiting clinical interpretability. We investigate whether pragmatic and temporal-acoustic markers derived from ``Cookie Theft'' picture descriptions can support interpretable AD classification.

\textbf{Methods:} Using the Pitt Corpus (309 AD and 243 healthy-control sessions), we extracted features through sentence--image alignment with vision--language models, capturing which picture regions were described (topic distribution), whether each region was mentioned or omitted (picture coverage), the spatial trajectory of topic switches, and discretized speech-pacing markers derived from forced alignment. These features were classified with three transparent models at session and patient level.

\textbf{Results:} At the session level, the classifiers reached AUCs of up to $0.742\pm0.030$; the best session-level configuration reached an accuracy of $0.685\pm0.031$ and an AUC of $0.738\pm0.039$. Patient-level aggregation further improved 29 of 30 metric–configuration pairs: the best patient-level configuration achieved an accuracy of $0.746\pm0.025$, sensitivity of $0.762\pm0.028$, specificity of $0.715\pm0.064$, F1 score of $0.799\pm0.019$, and AUC of $0.819\pm0.048$. Adding discretized pacing features did not improve classification. Feature-importance analysis showed that picture-content markers dominate, followed by pause-based temporal-acoustic features. Description-process maps and CLIP sentence--image alignment evaluation (accuracy up to $99.2\%$ for well-defined regions, as low as $31$--$40\%$ for the visually ambiguous regions) further supported interpretation of individual and group-level patterns.

\textbf{Conclusions:} Pragmatic and temporal-acoustic markers, combined with interpretable models and patient-level aggregation, enable transparent AD classification from picture-description speech; performance remains below that of black-box systems, but the most informative markers are directly interpretable.
}


\maketitle

\section{Background}\label{sec1}

Alzheimer's disease (AD) is the most common cause of dementia and remains a major challenge for health-care systems worldwide. Although disease-modifying therapies have recently entered clinical practice~\cite{FDA2023Leqembi,vanDyck2023Lecanemab,Sims2023Donanemab}, their clinical benefit is still modest, eligibility is restricted, and treatment requires specialized diagnostic work-up and monitoring. This reinforces the need for scalable, low-cost, and non-invasive tools that can support earlier assessment, risk stratification, and longitudinal monitoring. Current diagnostic pathways typically combine clinical assessment, neuropsychological testing, neuroimaging, and fluid biomarkers; however, these procedures may be costly, invasive, time-consuming, or unavailable outside specialized centers~\cite{AdvancesinbiomarkerdiscoveryandADdetection,Cummings}. Speech and language analysis has therefore gained increasing attention as a complementary approach, because it can be collected with minimal burden and may capture cognitive and communicative changes associated with AD.

Picture-description tasks are particularly well suited for this purpose. Unlike isolated cognitive tests or short verbal prompts, picture description requires participants to perceive a complex visual scene, identify relevant objects and actions, select salient information, organize it into a coherent narrative, and produce spoken language over time. The ``Cookie Theft'' picture from the Boston Diagnostic Aphasia Examination is one of the most widely used stimuli for eliciting such speech~\cite{PictureDescriptionTasks}. It has been extensively studied in AD research, especially through the Pitt Corpus~\cite{Becker1994}, which contains recordings and transcripts from individuals with dementia and cognitively healthy controls. The task is clinically informative because AD may affect several aspects of description behavior, including reduced information content, omission of salient events, repetition, inefficient sequencing, word-finding difficulty, hesitations, and slowed speech production.

Computational approaches to AD classification from picture-description speech have advanced rapidly in recent years. Shared benchmarks such as ADReSS and ADReSSo have encouraged the development of machine-learning and deep-learning systems based on linguistic, acoustic, and multimodal features~\cite{adresschallenge,luz2021adresso}. Several studies have reported strong classification performance using transformer-based language models, acoustic embeddings, or combinations of textual and acoustic representations~\cite{pappagari2020adress,edwards2020multiscale,haulcy2021classifying,balagopalan2021comparing,pan2021using}. Related work has also shown that acoustic and linguistic markers can support automated AD assessment across different clinical and linguistic settings~\cite{deLaFuenteGarcia2020Review,Agbavor2024MultilingualLLM,Ilias2022Explainable}. These studies demonstrate the value of speech and language features for automated cognitive assessment, while also highlighting the need for models whose outputs can be related to clinically meaningful behavior.

A central challenge is therefore to move beyond classification accuracy alone and model picture-description behavior in an interpretable way. In AD, the diagnostic signal is not only contained in the words that are produced, but also in how the description unfolds. Participants may omit important regions of the picture, revisit the same information repeatedly, describe the scene in a less organized order, or spend longer on specific utterances because of pauses, hesitations, or reduced fluency. These patterns correspond to pragmatic and temporal-acoustic markers that are well established in clinical descriptions of AD-related communication impairment~\cite{Cummings,speechinalzheimers,Favaro}. Capturing these markers requires a representation that links language to the visual scene and preserves the temporal structure of the spoken description.

Vision--language models provide a way to link spoken descriptions to the visual scene. By aligning sentences with regions of the Cookie Theft picture, they can estimate which elements are described at each point in the narrative. Prior studies have used CLIP-based alignment to analyze region-level focus in AD and healthy-control descriptions~\cite{heatmappaper}, aligned word timing with image regions during description~\cite{Heidarzadeh2023EyeTrackingWords}, and combined vision--language similarity with graph-based representations for AD recognition~\cite{Lee2025VLMGraphAD}. These studies support the feasibility of using vision--language models for content-based analysis of Cookie Theft descriptions. However, most existing approaches do not jointly model the order in which regions are described, repeated references, omissions, and utterance duration, although these aspects are central to the clinical interpretation of picture-description behavior.

The present study extends previous work on visual attention mapping by using vision--language alignment to model picture-description behavior more explicitly. Rather than only identifying which image regions are mentioned, the proposed approach derives structured markers of what participants describe, which elements they omit, whether they return to previously mentioned content, and how long they take to produce each part of the description. These markers combine sentence--image alignment with description trajectories and pacing features, thereby capturing pragmatic and temporal-acoustic aspects of Cookie Theft descriptions within an interpretable representation.

Using the Pitt Corpus, we evaluate whether these markers support AD classification with simple machine-learning models while also providing visual explanations of group- and individual-level description patterns. The study contributes an interpretable vision--language framework for modeling Cookie Theft descriptions, extends prior alignment-based approaches by incorporating description order, content coverage and duration, evaluates the benefit of aggregating evidence across a participant's repeated sessions, and assesses the trade-off between classification performance and explanatory value. The goal is not to maximize predictive accuracy, but to examine whether accessible picture-description speech can be represented in a way that is both clinically meaningful and computationally usable.

\section{Methods}
\subsection{Dataset}
\label{sec:dataset}
This study is based on the Pitt Corpus~\cite{Becker1994} from the University of Pittsburgh's Alzheimer's Research Program, distributed as part of DementiaBank~\cite{lanzi2023dementiabank}. The corpus consists of recordings and transcriptions of 292 participants; 194 contribute recordings to the dementia group (predominantly Alzheimer's or probable Alzheimer's disease) and 99 to the cognitively healthy control group, as one participant has recordings labeled as control and as dementia and therefore appears in both groups. Participants were instructed to observe the scene shown in the Cookie Theft picture~\cite{CookieTheftPicture} and provide a narrative description of the actions and details they perceived.
Expert clinicians labeled the recordings and assessed using the participants' Mini-Mental State Examination (MMSE) scores, which are provided as additional metadata~\cite{Becker1994}. 
The dataset consists of 309 sessions from AD patients and 243 sessions from the healthy-control (HC) group; because several participants completed more than one session, the same participant may contribute multiple, longitudinally spaced recordings. Of the 552 candidate sessions, two (one AD, one HC) have no audio recording and were excluded, yielding the 550-session analysis set used throughout Section~\ref{sec:Results}. The transcripts contain one utterance per line, which we treat as one sentence; this single segmentation is used for sentence--image alignment, forced alignment, and all features. Before alignment, the remaining CHAT transcription notation (utterance terminators, compound and lengthening markers, special-form codes) was removed, and omitted sounds were restored (e.g., \emph{fallin(g)} $\rightarrow$ \emph{falling}). This participant, whose recordings carry inconsistent diagnostic labels, was excluded from classification and from all feature diagnostics, leaving 546 sessions (305 AD, 241 HC) from 291 participants (193 AD, 98 HC). The cohort composition (without exclusions) is summarized in Table~\ref{tab:demographics}.

\begin{table}[!htpb]
\centering
\caption{Participant and session characteristics of the Pitt Corpus subset used in this study (552 candidate sessions, without exclusions). Values are reported at the participant level, except for the session counts; age and MMSE are taken at each participant's baseline (first analyzed) visit. One participant with recordings in both groups is counted in both columns (292 unique participants).}
\label{tab:demographics}
\setlength{\tabcolsep}{20pt}
\begin{tabular}{lcc}
\toprule
Characteristic & AD group & Healthy controls \\
\midrule
Participants, n & 194 & 99 \\
Sessions, n & 309 & 243 \\
Age, years (mean $\pm$ SD) & $71.2 \pm 8.6$ & $64.0 \pm 8.0$ \\
Sex, female/male (n) & 126/68 & 58/41 \\
MMSE (mean $\pm$ SD) & $19.9 \pm 5.4$ & $29.1 \pm 1.1$ \\
\bottomrule
\end{tabular}
\end{table}

\subsection{Feature Extraction}

\begin{figure}[h]
	\centering
	\includegraphics[width=\textwidth, keepaspectratio=true]{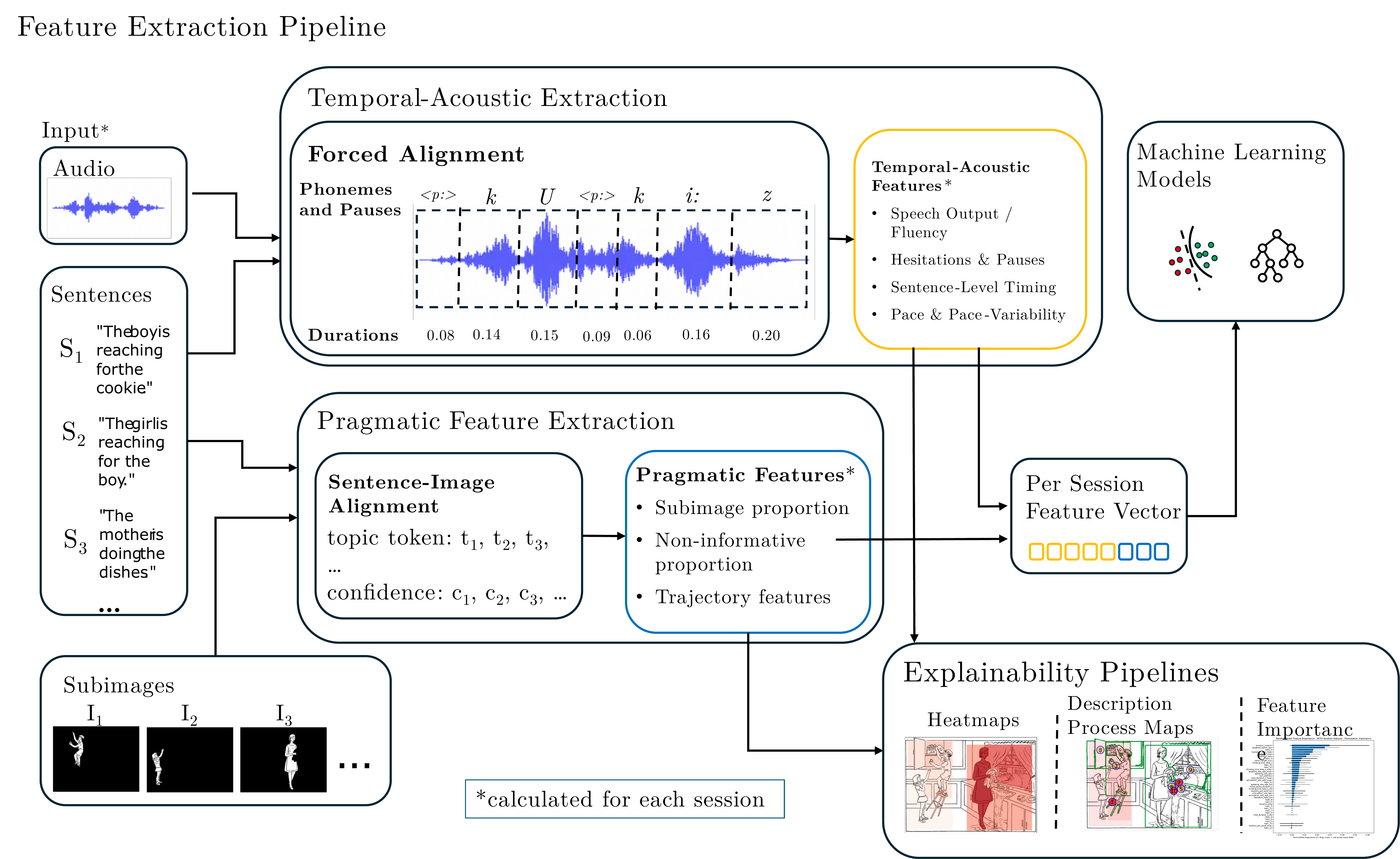}
	\caption{Sentence--image alignment and text--audio (forced) alignment pipeline used to derive pragmatic and temporal-acoustic features from picture-description speech: each transcript sentence is embedded jointly with the Cookie Theft subimages via a vision--language model to yield a topic token and confidence score, while the paired audio is forced-aligned to obtain phoneme- and pause-level durations; the two streams are combined into a single per-session feature vector, classified with three interpretable models, and additionally routed to the explainability pipeline (heatmaps, description-process maps, feature importance). *calculated per session}
	\label{fig:FeatureExtractionPipeline}
\end{figure}

We utilize sentence--image alignment and text--audio alignment to extract AD-specific features of picture-description speech from the Pitt Corpus (Figure~\ref{fig:FeatureExtractionPipeline}). Specifically, we generate pragmatic and temporal-acoustic features for subsequently classifying sessions of AD and HC patients using simple machine-learning models.

\subsubsection{CTP-Subimages}
\label{chap:Subimages}
The core idea underlying the multiple downstream tasks is to align an individual sentence describing the Cookie Theft picture with the corresponding topic or region of the image. This requires a set of images, that are utilized for every alignment. Therefore, we created a predefined set of 15 subimages containing singular elements (people, objects, etc.) and broader actions represented in the narrative of the Cookie Theft picture. Subimages depicting singular elements were created using a pretrained instance of the \texttt{hiera-large} variant of the \texttt{SAM~2} model~\cite{ravi2024sam2} for segmentation and include the individuals shown in the scene as well as objects they interact with and important elements that contribute to the main storyline. In addition, broader parts of the environment like the window and the floor are used to provide contextual background. 
Action-based subimages capture specific moments within the larger narrative of the picture and were manually extracted from the original Cookie Theft picture. The whole set includes 15 subimages (Figure~\ref{fig:SAM2}) and can be seen in full in the Appendix \ref{chap:SubimagesAppendix}.

\begin{figure}[h]
	\centering
	\includegraphics[width=\textwidth, keepaspectratio=true]{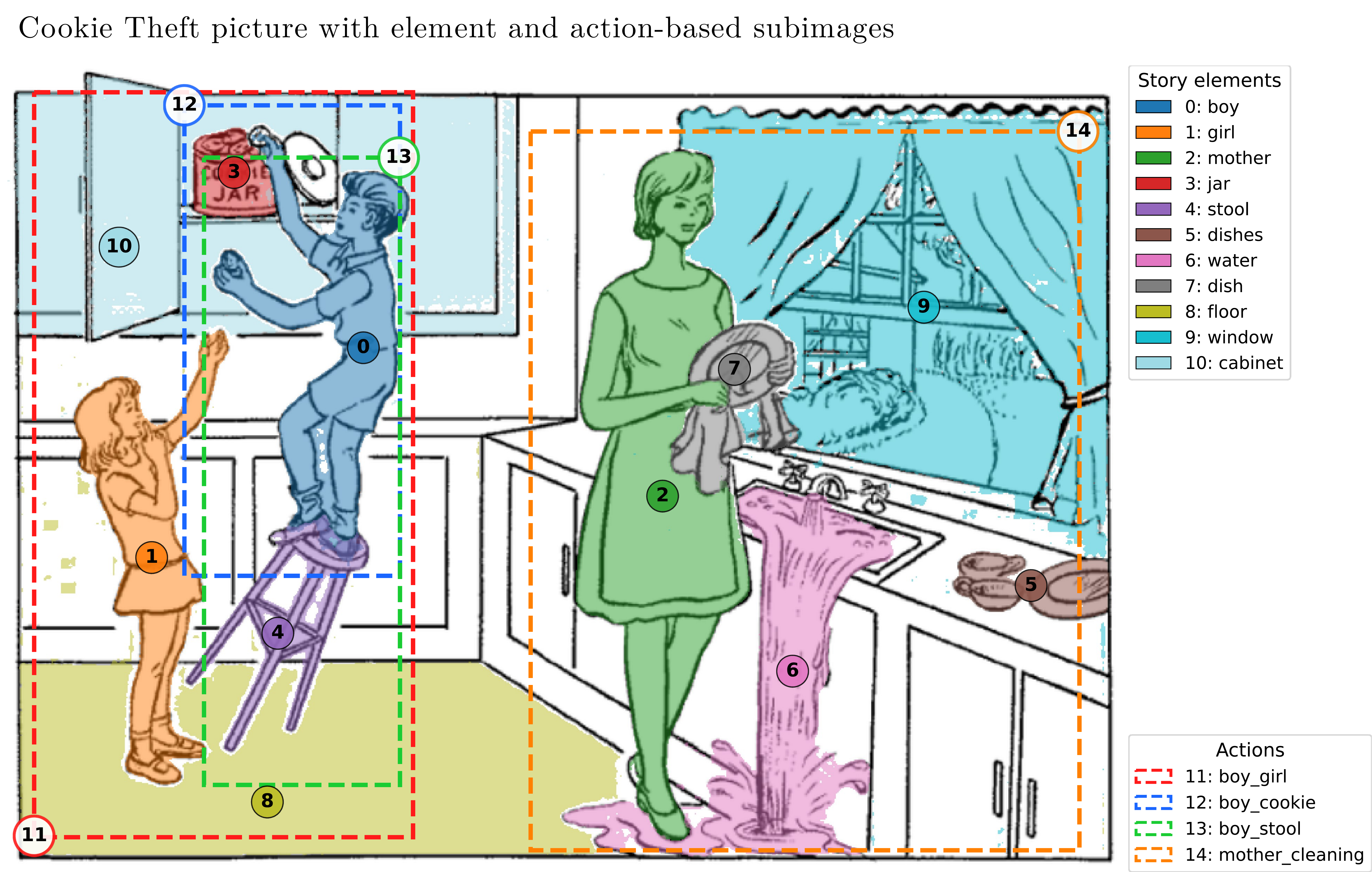}
	\caption{Element and action based subimages from the original Cookie Theft picture}
	\label{fig:SAM2}
\end{figure}

\subsubsection{Pragmatic Features}
\label{sec:pragmatic-features}
Pragmatic markers in picture description speech relate to coherence, informativeness, and relevance of the narrative. To extract pragmatic features from the transcripts, we identify which thematic elements of the story were addressed and how strongly or omitted by aligning individual sentences from the transcripts with the topics depicted in the picture. These topics are represented as $N=15$ discrete subimages of the overall scene
We utilize a vision--language model for sentence--image alignment and associate each sentence of the transcripts with the most relevant object, or part of the Cookie Theft picture, using zero-shot learning. This approach was adapted from the paper by Zhu et al.~\cite{heatmappaper} but was implemented independently as no code, \texttt{GitHub} repository, or other resources were provided with the paper. 

Sentence--image alignment is implemented as follows: Let $s$ denote a transcript sentence and $\{I_1, \dots, I_N\}$ the set of subimages. Before encoding, each subimage is cropped to its region, padded to a square, and resized to the CLIP input resolution of $224\times224$ pixels. The sentence and each subimage are encoded into a shared, $\ell_2$-normalized embedding space with the text and image encoders of the pretrained CLIP model~\cite{CLIP} (ViT-L/14), yielding embeddings $\mathbf{t}$ and $\mathbf{v}_k$ ($k = 1, \dots, N$), respectively. The similarity between the sentence and each image is computed as the cosine similarity between their embeddings,  scaled by CLIP's learned logit scale $\exp(\tau)$ (with $\exp(\tau) = 100$ in the pretrained model):
\begin{equation}
     \operatorname{logit}(s, I_k) = \exp(\tau) \cdot (\mathbf{t} \cdot \mathbf{v}_k).
 \end{equation}
These logits are transformed into a probability distribution over the $N$ images via a softmax function, a confidence score of correspondence between the sentence and each image:
 \begin{equation}
     P(I_k \mid s) = \frac{\exp\left(\operatorname{logit}(s, I_k)\right)}{\displaystyle\sum_{j=1}^{N} \exp\left(\operatorname{logit}(s, I_j)\right)}, \quad k = 1, \dots, N.
 \end{equation}
 The sentence is aligned to the image with the highest probability:
 \begin{equation}
     I^{*}(s) = \argmax_{k \in \{1, \dots, N\}} P(I_k \mid s),
 \end{equation}
 and the corresponding probability is reported as the model's confidence score for this alignment:
 \begin{equation}
     c(s) = P(I^{*}(s) \mid s) = \max_{k \in \{1, \dots, N\}} P(I_k \mid s).
 \end{equation}
Some utterances are not informative with respect to the picture, e.g., filler words, meta-comments, or content unrelated to the scene. A sentence with $c(s) < 0.25$ therefore receives a non-informative token instead of a subimage label. Every other sentence is encoded with the token of $I^{*}(s)$.

Topic distributions are computed as follows: Let $S$ denote the set of sentences of a session. A distribution based only on the argmax tokens would discard the alignment uncertainty of the individual sentences. We therefore compute the topic distribution from the full probability vectors: the \emph{Subimage$_k$ proportion} is the mean probability of subimage $k$ over all sentences of the session,
\begin{equation}
    \bar{P}_k = \frac{1}{|S|} \sum_{s \in S} P(I_k \mid s).
\end{equation}
The \emph{Non-informative proportion} is the share of sentences in $S$ with $c(s) < 0.25$.

A region can be clearly mentioned once and still have a small proportion. We therefore also capture omissions directly, in the spirit of earlier topic-coverage features~\cite{yancheva2016} but without hand-crafted lists of information units. The \emph{Subimage$_k$ coverage} is the strongest alignment evidence in the session that region $k$ was described at all,
\begin{equation}
    C_k = \max_{s \in S} P(I_k \mid s),
\end{equation}
so a low value indicates that the region was never clearly addressed. In addition, \emph{Subimages Covered} counts the distinct subimages, out of all $N$, to which at least one sentence of the session was confidently assigned ($c(s) \geq 0.25$).

Some subimages are almost never the best match for a sentence, so their proportion and coverage features carry hardly any variation. We therefore exclude every subimage that was confidently assigned to fewer than 1.5\,\% of all 6{,}941 sentences of the analysis set from the proportion and coverage features. It removes seven subimages: boy, jar, dishes, water, dish, floor, and cabinet. Sentences about these elements are largely absorbed by the corresponding action subimages (e.g., boy--cookie, mother cleaning). The remaining eight subimages are girl, mother, stool, window, boy--girl, boy--cookie, boy--stool, and mother cleaning.

To also account for the description procedure, we derive trajectory features from the token sequence of a session. Non-informative tokens are skipped, so a \emph{topic switch} is a change between two consecutive informative sentences that are aligned to different subimages; consecutive sentences with the same subimage do not count as a switch. The distance of a switch is the Euclidean distance between the centers of the two subimages, in pixel coordinates of the original picture. Three trajectory descriptors are computed per session, all on the full set of $N$ subimages: \emph{Switch Count}, the number of topic switches; \emph{Total Switch Distance}, the sum of the switch distances; and \emph{Mean Switch Distance}, the total distance divided by the number of switches, set to 0 for sessions without a switch.

Table~\ref{tab:pragmatic_features} summarizes the resulting 21 pragmatic features. Together, they capture which elements of the picture were described and how strongly, which were omitted, whether utterances were unrelated to the depicted scene, and how structured or scattered the description sequence was.

\begin{table}[!htbp]
\centering
\renewcommand{\arraystretch}{1.25}
\begin{tabularx}{\textwidth}{@{} p{0.24\textwidth} p{0.32\textwidth} p{0.37\textwidth} @{}}
\toprule
\textbf{Feature} & \textbf{Description} & \textbf{Computation} \\
\midrule

\makecell[tl]{\textbf{Subimage$_k$ proportion}\\(8 subimages)} &
How much a thematic element of the picture was addressed (soft topic distribution). &
Mean CLIP probability $P(I_k \mid s)$ of subimage $k$ over all sentences of the session. \\

\addlinespace

\makecell[tl]{\textbf{Subimage$_k$ coverage}\\(8 subimages)} &
Whether a thematic element was described at all; low values indicate omission. &
Maximum CLIP probability $P(I_k \mid s)$ of subimage $k$ over all sentences of the session. \\

\addlinespace

\textbf{Subimages Covered} &
Breadth of the description. &
Number of distinct subimages (out of 15) with at least one sentence of confidence $c(s) \geq 0.25$. \\

\addlinespace

\makecell[tl]{\textbf{Non-informative}\\\textbf{proportion}} &
Share of utterances that could not be reliably matched to any subimage. &
Number of sentences with confidence $c(s) < 0.25$, divided by the number of sentences in the session. \\

\addlinespace

\makecell[tl]{\textbf{Trajectory features}\\(Switch Count,\\Total Switch Distance,\\Mean Switch Distance)} &
Number of topic switches and the spatial distance they cover; reflects the description strategy (systematic vs.\ scattered). &
Non-informative sentences are skipped; a switch is a change between consecutive sentences aligned to different subimages. Distance is the Euclidean distance between subimage centers (pixels); Mean Switch Distance is the total distance divided by the number of switches (0 without switches). \\

\bottomrule
\end{tabularx}

\vspace{0.5em}
\small
The eight subimages are those confidently assigned to at least 1.5\,\% of all sentences: girl, mother, stool, window, boy--girl, boy--cookie, boy--stool, and mother cleaning. Trajectory features and Subimages Covered use all 15 subimages.
\caption{Pragmatic feature vector entries (topic distribution, picture coverage, and trajectory) derived per session for classification.}
\label{tab:pragmatic_features}
\end{table}

\subsubsection{Temporal-Acoustic Features}
\label{sec:temporal-acoustic}

Temporal-acoustic markers of spontaneous speech manifest as slower articulation rates, higher hesitation ratios, and longer pauses in AD patients. Based on these markers, we derive temporal-acoustic features regarding speech durations and pause metrics from speech recordings and transcripts. Specifically, we use the MAUS WebService~\cite{WebMaus,schiel2001automatic,bas_tutorial} to perform forced alignment for transcripts and recordings of the Pitt Corpus, resulting in duration values for phonemes and silent pauses.

Based on these alignments we compute pooled session-level totals and their per-sentence mean/standard-deviation summaries (Table~\ref{tab:temporal_features}). The pooled features are: (i) \textit{Speaking Rate}, total words divided by total session duration (speech plus within-sentence pauses); (ii) \textit{Articulation Rate}, total words divided by total phonation time (speech only, pauses excluded); (iii) \textit{Hesitation Ratio}, the proportion of session time occupied by silent pauses of at least 250\,ms (i.e., total hesitation-pause time divided by total session duration), capturing thinking time and word-finding difficulty; (iv) \textit{Thinking Time}, the summed duration of all hesitation pauses; and (v) \textit{Mean Pause Duration}, total hesitation time divided by the number of hesitation pauses. The 250\,ms threshold follows the conventional boundary between articulatory and hesitation pauses introduced by Goldman-Eisler~\cite{syllablesperword}. For each of the rate- and duration-based pooled features (excluding Mean Pause Duration), we additionally compute the mean and standard deviation across sentences within a session, capturing intra-session variability in pacing (mean/std columns in Table~\ref{tab:temporal_features}).

Hesitations also occur between utterances. We therefore additionally summarize the silent intervals between consecutive sentences, from the first to the last word of the session (silence before the first and after the last sentence is ignored), again counting only pauses of at least 250\,ms: \textit{Between-Sentence Pause Duration}, the mean duration of these pauses; \textit{Between-Sentence Pauses per Minute}; \textit{Long Pauses per Minute}, counting pauses of at least 2\,s; and \textit{Pause Time Ratio}, the total within- and between-sentence pause time divided by the time from the first to the last word. Together with the pooled features and their per-sentence summaries, this yields 19 temporal-acoustic features.

To capture discretized pacing categories, we additionally bucket each sentence's duration-per-word (sentence duration including within-sentence pauses, divided by its word count) into \emph{short}, \emph{medium}, and \emph{long} categories, using thresholds of 0.21\,s/word and 0.50\,s/word (approximately 4.8 and 2.0 words/s). The thresholds were set heuristically, informed by typical articulation-rate and syllables-per-word estimates~\cite{articulationrate,syllablesperword}, to separate fast, typical, and slow sentence-level delivery. Averaging these per-sentence category labels over a session yields three session-level pacing proportions -- \emph{Fast-Pace Proportion}, \emph{Typical-Pace Proportion}, and \emph{Slow-Pace Proportion} -- corresponding to the short, medium, and long duration-per-word buckets, respectively; the continuous (non-bucketed) duration-per-word is additionally summarized by its \emph{Mean Pace} and \emph{Pace Variability} (standard deviation) across sentences. These five discretized/derived pacing features are used both for the classification ablation in Section~\ref{sec:classification-results} and for the color-coding of the description-process maps (Section~\ref{sec:process-maps}).

\begin{table}[h]
\centering
\caption{Temporal-acoustic feature set derived from forced alignment. Pooled features are computed once per session; mean/std features additionally summarize the corresponding per-sentence value across the session. Hesitation pauses are silent intervals of at least 250\,ms. The 19 features in the upper two blocks are part of the 40-feature baseline set; the five pacing features (bottom two rows) are added on top of it to form the 45-feature extended set used in the ``with pacing'' classification condition.}
\label{tab:temporal_features}
\begin{tabular}{p{0.30\textwidth} p{0.62\textwidth}}
\toprule
\textbf{Feature(s)} & \textbf{Description} \\
\midrule
Speaking Rate (words/s) (+ mean/std) & Words per second including within-utterance pauses. \\
Articulation Rate (words/s) (+ mean/std) & Words per second of phonation time only (pauses excluded). \\
Hesitation Ratio (+ mean/std) & Proportion of time occupied by silent hesitation pauses. \\
Thinking Time (s) (+ mean/std) & Summed duration of hesitation pauses. \\
Mean Pause Duration (s) & Mean duration of individual hesitation pauses. \\
Sentence Duration (s) (mean/std only) & Per-sentence total utterance duration. \\
\midrule
Between-Sentence Pause Duration (s) & Mean duration of the hesitation pauses between consecutive sentences. \\
Between-Sentence Pauses per Minute & Number of between-sentence hesitation pauses per minute. \\
Long Pauses per Minute & Number of between-sentence pauses of at least 2\,s per minute. \\
Pause Time Ratio & Within- plus between-sentence pause time divided by the time from the first to the last word. \\
\midrule
Fast-/Typical-/Slow-Pace Proportion & Proportion of sentences whose duration-per-word falls below 0.21\,s/word, between 0.21 and 0.50\,s/word, or above 0.50\,s/word, respectively. \\
Mean Pace / Pace Variability (s/word) & Mean and standard deviation of the continuous (non-bucketed) duration-per-word. \\
\bottomrule
\end{tabular}
\end{table}

\subsection{Classification Framework}
\label{sec:classification-framework}

Using all previously computed features, session-wise, we classify AD and HC sessions with three classifiers of increasing structural complexity but retained interpretability: a support vector machine (SVM), a random forest, and a gradient-boosted decision-tree ensemble (LightGBM~\cite{ke2017lightgbm}). We evaluate two feature-set configurations: a 40-feature set combining the topic-distribution, picture-coverage, trajectory, and continuous temporal-acoustic features described above (9 topic-distribution, 9 coverage, 3 trajectory, and 19 temporal-acoustic features), and a 45-feature extended set that additionally includes the five discretized pacing features (Section~\ref{sec:temporal-acoustic}). All features are standardized within the cross-validation pipeline. For the SVM, the topic-distribution columns (non-informative proportion and the eight subimage proportions) are additionally reduced via PCA, retaining 95\,\% of the variance (eight of nine components in every fold), to limit dimensionality relative to sample size; the random forest and LightGBM classifiers use the full, non-reduced feature set, consistent with their built-in capacity to handle correlated and high-dimensional inputs. Within each training fold, the minority class is then randomly oversampled to balance AD and HC; since oversampling is part of the cross-validation pipeline, held-out data are never resampled. SVM class probabilities are obtained by sigmoid (Platt) calibration on internally cross-validated decision values.

Models are evaluated with participant-grouped, stratified 5-fold cross-validation at the session level, and hyperparameters are tuned per fold via a nested, likewise grouped 3-fold grid search scored by the area under the receiver-operating-characteristic curve (AUC), which does not depend on the decision threshold tuned below (SVM: kernel type (linear or radial basis function), $C$, $\gamma$; random forest: number of trees, maximum depth, minimum samples per split; LightGBM: number of leaves, maximum depth, learning rate, minimum child samples, number of estimators; selected values are reported in Section~\ref{sec:classification-results}).
Since several participants have repeated sessions, we group individual sessions by participant ID in both the outer split (stratified cross-validation) and the inner split (grid-search cross-validation, nested within each outer training fold), to avoid samples from the same patient being part of train and test splits. Rather than the default 0.5 probability cutoff, we tune the decision threshold within each outer training split, using out-of-fold predictions from the inner cross-validation, by maximizing Youden’s $J$ statistic (sensitivity $+$ specificity $-1$), which balances sensitivity and specificity under class imbalance and thus complements the oversampling at decision time. The tuned threshold is then applied unchanged to the outer validation fold, and the mean tuned threshold across outer folds is reported alongside each configuration.

Because several participants contribute more than one session, we additionally report a patient-level evaluation: within each fold, the session-level predicted probabilities are averaged across all sessions belonging to the same participant, and the same fold-tuned Youden's-$J$ threshold is applied once per participant to obtain a single patient-level prediction. This aggregation is intended to reduce session-level noise (e.g., an atypically short or off-topic single recording) by pooling evidence across a participant's available recordings, and is evaluated separately from, and in addition to, the session-level protocol (Section~\ref{sec:patient-level}).

\subsection{Explainability and Visualization}

The following paragraphs introduce three complementary techniques for visualizing and interpreting pragmatic and temporal-acoustic markers of picture-description speech: feature-importance analysis of the classifiers themselves, group-level focus-area heatmaps, and individual-level description-process maps. Together, they provide visualizations at the group and individual level that extend the explainability and interpretability of the classification results and of disease-related patterns.

\subsubsection{Feature Importance}
\label{sec:feature-importance}
To identify which features drive the classification decisions, we compute SHAP (SHapley Additive exPlanations)~\cite{lundberg2017unified} feature importances for the trained random forest classifier, separately for the 40-feature (without pacing) and 45-feature (with pacing) configurations described in Section~\ref{sec:classification-framework}. The random forest was chosen for this analysis because it attains the highest patient-level accuracy, F1 score, and AUC, our headline configuration (Table~\ref{tab:classification_patient}), and because, as a tree ensemble, it admits exact and efficient SHAP attribution via TreeSHAP~\cite{lundberg2020local}; the LightGBM classifier yields the same top-ranked features. SHAP was chosen over impurity-based (Gini) importance because several of the pragmatic and acoustic features are correlated with one another. Impurity-based measures are known to be distorted by such collinearity; SHAP attributions are less distorted than impurity-based measures, though credit is still shared among correlated features (e.g., the pacing features correlate with Speaking Rate up to $|r|=0.860$; Section~\ref{sec:pacing-diagnostics}), so the importance of individual correlated features is interpreted jointly rather than in isolation. For each cross-validation fold, SHAP values are computed for the held-out test predictions and pooled across folds. We use the TreeSHAP algorithm~\cite{lundberg2020local} in its default path-dependent mode without an explicit background dataset, so absent features are marginalized using the training sample counts stored in the fitted trees (i.e., the oversampled training data of the respective fold), and SHAP values are expressed in units of the random forest's predicted AD probability. Feature importance is summarized as the mean absolute SHAP value per feature and displayed as horizontal bar charts (Figures~\ref{fig:feat_importance_noduration} and~\ref{fig:feat_importance_duration}), ranked from most to least important and colored by the direction of association (whether higher feature values push predictions toward AD or HC), to identify which pragmatic and temporal-acoustic markers contribute most to distinguishing AD from HC sessions.

\subsubsection{Heatmap Generation}
\label{sec:HeatmapGeneration}
We compute focus-area heatmaps to visualize the topic distribution of each group on the Cookie Theft picture, building upon the heatmaps of Zhu et al.~\cite{heatmappaper}. The heatmaps are computed directly from the sentence-level alignments used for the classification features (Section~\ref{sec:pragmatic-features}), so that the visualization and the classifiers rest on the same subimage assignments. Only confidently aligned sentences ($c(s)\geq0.25$) are used, i.e., non-informative sentences do not shape the heatmaps. For each participant, we compute the share of these sentences assigned to each subimage; the shares are then averaged over the participants of each group, so that participants with long descriptions or many sessions do not dominate the group heatmap. As in the classification, the participant with inconsistent labels across recordings is excluded.

Two design choices keep the heatmaps comparable between the groups. First, each pixel shows the share of a single region: the action subimages are drawn first and the object subimages on top of them, instead of adding the contributions of overlapping regions (e.g., the window lies inside the mother-cleaning action region and would otherwise inherit its share). Second, both group heatmaps use a common color scale, rather than each being normalized to its own maximum. In addition, we compute a difference heatmap that displays, per region, the difference between the AD and HC means; for each region, a 95\,\% confidence interval of the group difference is obtained by bootstrapping participants within each group (2{,}000 resamples).

The resulting heatmaps enable a group-wise comparison based solely on topic-related statements and visualize the topic-distribution features that are used in classification.

\subsubsection{Description Process Maps}
\label{sec:process-maps}

\begin{figure}[h]
	\centering
	\includegraphics[width=\textwidth, keepaspectratio=true]{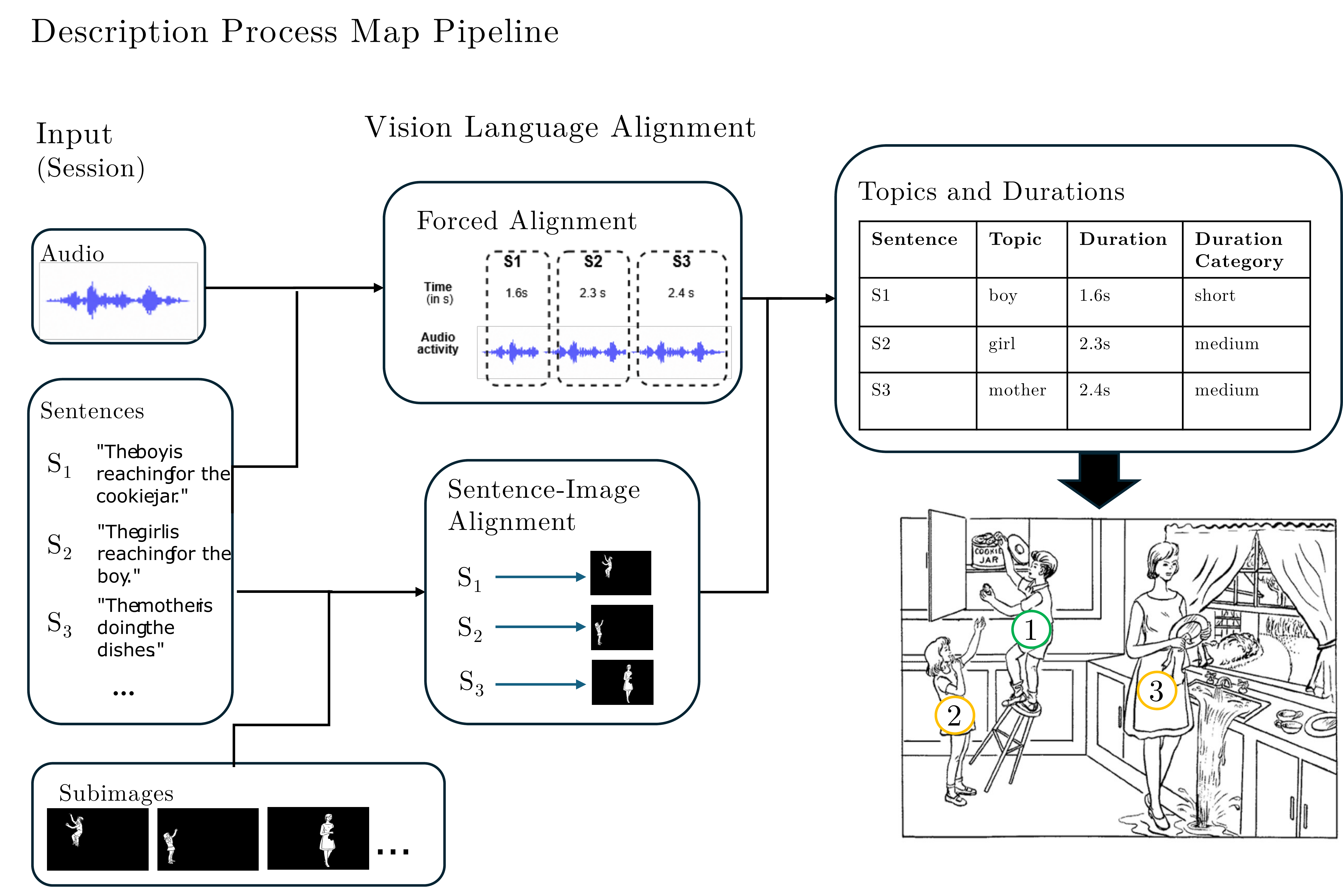}
	\caption{Overview of the Description Process Maps pipeline. Audio, sentences and subimages of one session are used as inputs for vision--language alignment (left). The resulting data is used to generate description process maps (right).}
	\label{fig:ProcessMapPipeline}
\end{figure}

To visualize individual description processes, we create description process maps (Figure~\ref{fig:ProcessMapPipeline}). These maps visualize the description order and the description duration to reflect the patient's information management and whether certain regions are omitted, others are repeatedly mentioned, or specific areas receive more emphasis.

The pipeline utilizes sentence--image alignment to determine the sequence of described topics. Consistent with the pragmatic-feature extraction described above, we predict a subimage for every sentence of a participant's session. To visualize the sequence, we enumerate the mentioned areas of the Cookie Theft picture visually. Sentences flagged as non-informative (based on sentence--image alignment confidence) are not placed on the picture; they keep their position in the sentence numbering, so gaps in the numbering mark non-informative sentences. Additionally, comparing with all available subimages, we color mentioned subimages green and left-out subimages red. Using the phoneme-level duration values from the temporal-acoustic alignment described in Section~\ref{sec:temporal-acoustic}, we also visualize the description durations: by dividing each sentence duration by its word count, we calculate the description duration per sentence and categorize the result into the same short/medium/long buckets (0.21\,s/word and 0.50\,s/word thresholds) used for the Fast-/Typical-/Slow-Pace classification features. The categories are then color-coded into the enumeration circles on the Cookie Theft picture (green: fast; orange: typical; red: slow; shown in the legend of each map).

Description process maps enable a quick overview of what was described and in what order. Together with the colored durations they compose a visual image that describes pragmatic and temporal-acoustic markers of AD.

This improves understanding of the extracted features used for classification and makes AD more tangible with respect to picture descriptions.

\subsection{CLIP Sentence--Image Alignment Evaluation}
\label{chap:EvaluateCLIP}

To systematically evaluate CLIP's performance on the sentence--image alignment task, a controlled experimental setup was designed using a pseudo-labeling approach. This setup provides a classic classification problem with defined evaluation criteria. Sentence embeddings from a BERT-based encoder~\cite{devlin2019bert} were first clustered using the $k$-means algorithm to group semantically similar sentences. Clustering was performed separately for the AD and HC groups, and the resulting clusters were visualized using a scatterplot to facilitate interpretation and manual annotation. Each cluster was then manually assigned one or more subimage labels reflecting its general topic with respect to the Cookie Theft picture. For every sentence within a cluster, CLIP was used to predict the most relevant subimage via sentence--image alignment. A prediction was considered correct if the selected subimage matched any of the manually assigned labels associated with that cluster. These accuracy rates were subsequently used to evaluate alignment quality, particularly with respect to the AD and HC groups. Additionally, incorrect predictions were categorized based on the combination of true and predicted labels; the most frequent misclassifications were then examined to gain insight into CLIP's classification behavior. Clusters composed primarily of text unrelated to the image were excluded from the accuracy analysis (marked ``excluded'' in Tables~\ref{tab:cluster_summaryAD} and~\ref{tab:cluster_summaryHC}). CLIP predictions use the same model and subimage preprocessing as the feature extraction (Section~\ref{sec:pragmatic-features}). The evaluation is based on the sentences of an earlier sentence extraction of the transcripts, for which the sentence embeddings were computed once (6{,}956 sentences: 3{,}854 AD, 3{,}102 HC); they differ slightly from the 6{,}941 sentences of the analysis set used for the features.
The number of clusters $K$ was set to 9: although silhouette-score analysis~\cite{silhouette} indicated that a lower $K$ (typically between 4 and 6) might be optimal, especially given outliers in the AD group, such small values often led to semantically broad and mixed clusters. $K=9$ was therefore chosen as a practical compromise, balancing clustering coherence with the approximate number of distinct objects and actions present in the scene (estimated at around 15).

\subsection{Experimental Setup and Evaluation Metrics}
\label{sec:experimental-setup}

All classifiers are evaluated with participant-grouped, stratified 5-fold cross-validation at the session level (Section~\ref{sec:classification-framework}) on the 546 sessions of 291 participants (Section~\ref{sec:dataset}); folds are stratified on the AD/HC label to preserve the class ratio in each split and grouped by participant, to avoid the same participant appearing in both the training and test partition of the given fold. We report accuracy, sensitivity (recall on the AD class), specificity (recall on the HC class), F1 score (harmonic mean of precision and sensitivity for the AD class), and the area under the receiver-operating-characteristic curve (AUC), each as the mean $\pm$ standard deviation (SD) across the five folds.
For each configuration, we additionally report the mean of the per-fold Youden's-$J$-optimal decision thresholds, the metrics obtained with the default 0.5 cutoff for reference, and the grid-search-selected hyperparameters (most frequent value across the five folds).

For the patient-level evaluation (Section~\ref{sec:classification-framework}), session-level predicted probabilities are averaged per participant within each test fold and thresholded once using the same fold's tuned cutoff, yielding one prediction per participant per fold; the same five metrics are then computed over these patient-level predictions.

\section{Results}
\label{sec:Results}

\subsection{Feature Diagnostics}
\label{sec:pacing-diagnostics}

Before turning to classification, we examined how the discretized pacing features (Section~\ref{sec:temporal-acoustic}) relate to the continuous temporal-acoustic features already present in the baseline set, and which picture-content features differ between the groups. All diagnostics are computed on participant-level means ($n=291$), since repeated recordings of the same participant would otherwise inflate the Pearson correlations; one participant with inconsistent labels across recordings is excluded.

\textbf{Pacing features.} The pacing features are strongly collinear with the continuous Speaking Rate already in the baseline set (e.g., Slow-Pace Proportion $r=-0.860$, Typical-Pace Proportion $r=0.769$) and less so with Mean Pause Duration ($|r|\le0.52$). AD participants show a higher Slow-Pace Proportion (0.431 vs.\ 0.360) and a lower Typical-Pace Proportion (0.473 vs.\ 0.543) than HC participants, consistent with slowed, more effortful production. Four of the five pacing features correlate with the label in the clinically expected direction, but only weakly ($|r|\le0.16$), and Fast-Pace Proportion does not differ between groups (0.097 vs.\ 0.096). Repeated recordings of the same participant agree only moderately on the pacing features (ICC(1) between 0.06 and 0.34); since these recordings are often years apart, within-participant variance also reflects disease progression.

\textbf{Picture-content and coverage features.} Several content features differ clearly between the groups (Table~\ref{tab:content_diagnostics}). The strongest association is found for Subimage ``window'' Coverage: AD participants describe the window and the outdoor scene clearly far less often than HC participants (0.278 vs.\ 0.544, $r=-0.428$), and the window proportion shows the same pattern. References to the girl are likewise reduced in AD, and AD participants cover fewer distinct subimages (4.70 vs.\ 5.22). Coverage of the central storyline (boy--cookie, mother cleaning) is close to ceiling in both groups, so the significant differences there are small. A transcript keyword check confirms the window pattern independently of the alignment: at least one sentence mentioning the window or the outdoor scene (e.g., \emph{window}, \emph{curtains}, \emph{outside}, \emph{garden}, \emph{tree}) occurs in 76\,\% of HC but only 40\,\% of AD sessions (participant level $r=-0.440$), and sessions with such a mention have a much higher window coverage than sessions without (0.657 vs.\ 0.093).

\begin{table}[!htpb]
\centering
\small
\caption{Participant-level means of selected picture-content and coverage features by group and their Pearson correlation with the label ($+$: higher in AD; $n=291$, one participant with inconsistent labels across recordings excluded). $^{*}p<.05$, $^{**}p<.01$, $^{***}p<.001$ (raw p-values). Coverage of the mother, stool, boy--girl, and boy--stool subimages does not differ significantly between groups.}
\label{tab:content_diagnostics}
\begin{tabular*}{\textwidth}{@{\extracolsep{\fill}}lccc@{}}
\toprule
Feature & HC & AD & Corr.\ with label \\
\midrule
Subimage ``window'' Coverage & 0.544 & 0.278 & $-0.428^{***}$ \\
Subimage ``window'' Proportion & 0.079 & 0.044 & $-0.366^{***}$ \\
Subimage ``girl'' Coverage & 0.337 & 0.181 & $-0.283^{***}$ \\
Subimage ``girl'' Proportion & 0.037 & 0.023 & $-0.235^{***}$ \\
Subimage ``boy cookie'' Coverage & 0.891 & 0.819 & $-0.169^{**}$ \\
Subimages Covered & 5.22 & 4.70 & $-0.157^{**}$ \\
Subimage ``mother cleaning'' Coverage & 0.986 & 0.961 & $-0.123^{*}$ \\
\bottomrule
\end{tabular*}
\end{table}

\subsection{Classification Performance}
\label{sec:classification-results}

Table~\ref{tab:classification_session} reports session-level classification performance for the topic + coverage + trajectory + temporal-acoustic feature set (40 features, ``without pacing'') and for the extended set that additionally includes the five discretized pacing features (45 features, ``with pacing''), each combined with an SVM, random forest, or LightGBM classifier. Table~\ref{tab:classification_patient} reports the corresponding patient-level performance, obtained by averaging session-level probabilities per participant within each fold and re-applying the fold-tuned Youden's-$J$ threshold (Section~\ref{sec:classification-framework}).

\begin{table}[!htpb]
\centering
\setlength{\tabcolsep}{4pt}
\caption{Session-level classification performance (546 sessions; participant-grouped 5-fold cross-validation, mean $\pm$ SD). PCA-reduced topic-distribution features are used in the SVM pipeline only. RF: random forest; LGBM: LightGBM. ``Pacing'' indicates whether the five discretized pacing features (Section~\ref{sec:temporal-acoustic}) are included in addition to the topic, coverage, trajectory, and continuous temporal-acoustic features: No = 40 features total; Yes = 45 features total.}
\label{tab:classification_session}
\begin{tabular}{lcccccc}
\toprule
Model & Pacing & Acc. & Sens. & Spec. & F1 & AUC \\
\midrule
SVM & No & $0.643 \pm 0.037$ & $0.567 \pm 0.056$ & $0.739 \pm 0.071$ & $0.639 \pm 0.040$ & $0.710 \pm 0.034$ \\
RF & No & $\mathbf{0.685 \pm 0.031}$ & $0.698 \pm 0.052$ & $0.668 \pm 0.055$ & $\mathbf{0.712 \pm 0.033}$ & $0.738 \pm 0.039$ \\
LGBM & No & $0.678 \pm 0.040$ & $0.669 \pm 0.096$ & $0.689 \pm 0.110$ & $0.696 \pm 0.049$ & $0.737 \pm 0.035$ \\
\addlinespace
SVM & Yes & $0.661 \pm 0.036$ & $0.623 \pm 0.108$ & $0.709 \pm 0.164$ & $0.669 \pm 0.043$ & $0.694 \pm 0.048$ \\
RF & Yes & $0.672 \pm 0.038$ & $0.652 \pm 0.089$ & $0.697 \pm 0.069$ & $0.687 \pm 0.051$ & $0.741 \pm 0.041$ \\
LGBM & Yes & $0.665 \pm 0.048$ & $0.593 \pm 0.100$ & $0.756 \pm 0.055$ & $0.660 \pm 0.069$ & $\mathbf{0.742 \pm 0.030}$ \\
\bottomrule
\end{tabular}
\end{table}

\begin{table}[!htpb]
\centering
\setlength{\tabcolsep}{4pt}
\caption{Patient-level classification performance (291 participants; session-level probabilities averaged per participant within each fold, fold-tuned Youden's-$J$ threshold applied once per participant; participant-grouped 5-fold cross-validation, mean $\pm$ SD). RF: random forest; LGBM: LightGBM. ``Pacing'' as defined in Table~\ref{tab:classification_session}.}
\label{tab:classification_patient}
\begin{tabular}{lcccccc}
\toprule
Model & Pacing & Acc. & Sens. & Spec. & F1 & AUC \\
\midrule
SVM & No & $0.687 \pm 0.063$ & $0.621 \pm 0.065$ & $0.817 \pm 0.116$ & $0.724 \pm 0.058$ & $0.765 \pm 0.074$ \\
RF & No & $\mathbf{0.746 \pm 0.025}$ & $0.762 \pm 0.028$ & $0.715 \pm 0.064$ & $\mathbf{0.799 \pm 0.019}$ & $\mathbf{0.819 \pm 0.048}$ \\
LGBM & No & $0.715 \pm 0.049$ & $0.693 \pm 0.130$ & $0.753 \pm 0.232$ & $0.758 \pm 0.057$ & $0.814 \pm 0.055$ \\
\addlinespace
SVM & Yes & $0.691 \pm 0.047$ & $0.674 \pm 0.132$ & $0.725 \pm 0.227$ & $0.737 \pm 0.058$ & $0.765 \pm 0.069$ \\
RF & Yes & $0.736 \pm 0.051$ & $0.716 \pm 0.099$ & $0.776 \pm 0.080$ & $0.778 \pm 0.059$ & $0.816 \pm 0.057$ \\
LGBM & Yes & $0.667 \pm 0.057$ & $0.560 \pm 0.098$ & $0.878 \pm 0.039$ & $0.685 \pm 0.078$ & $0.797 \pm 0.045$ \\
\bottomrule
\end{tabular}
\end{table}

The grid search consistently selected a strongly regularized linear SVM ($C=0.1$, linear kernel in all folds without and in four of five folds with pacing features). For the tree ensembles, the selected values varied across folds; the most frequent values were, for the random forest, a maximum depth of 10 and a minimum of 10 samples per split, with 200 (without pacing) or 400 trees (with pacing), and, for LightGBM with pacing features, a learning rate of 0.1, unrestricted depth, 31 leaves, 100 estimators, and a minimum of 5 child samples (without pacing features, no LightGBM setting was selected in more than three of five folds). Mean tuned Youden's-$J$ thresholds (Table~\ref{tab:thresholds}) were close to 0.5 for the SVM and the random forest (0.52--0.55), but higher for LightGBM (0.66 without and 0.82 with pacing features) and, without pacing features, highly variable across folds (0.17--0.86), reflecting less well-calibrated probabilities of the boosted ensemble. Compared with the default 0.5 cutoff, the tuned thresholds trade sensitivity for specificity: with the 0.5 cutoff, sensitivity is higher and specificity lower in all six configurations, while session-level accuracy and F1 change by at most 0.02 and 0.052, respectively.

\begin{table}[!htpb]
\centering
\small
\setlength{\tabcolsep}{4pt}
\caption{Mean (range across folds) of the fold-tuned Youden's-$J$ thresholds and, for reference, accuracy and F1 score obtained with the default 0.5 cutoff at the session and patient level (mean over the five folds). RF: random forest; LGBM: LightGBM.}
\label{tab:thresholds}
\begin{tabular}{llccccc}
\toprule
& & & \multicolumn{2}{c}{Session, cutoff 0.5} & \multicolumn{2}{c}{Patient, cutoff 0.5} \\
\cmidrule(lr){4-5}\cmidrule(lr){6-7}
Model & Pacing & Youden threshold & Acc. & F1 & Acc. & F1 \\
\midrule
SVM & No & 0.551 (0.519--0.606) & 0.661 & 0.686 & 0.732 & 0.782 \\
RF & No & 0.522 (0.469--0.554) & 0.665 & 0.706 & 0.746 & 0.804 \\
LGBM & No & 0.658 (0.169--0.863) & 0.681 & 0.716 & 0.749 & 0.806 \\
\addlinespace
SVM & Yes & 0.538 (0.501--0.608) & 0.654 & 0.684 & 0.701 & 0.761 \\
RF & Yes & 0.540 (0.512--0.599) & 0.679 & 0.718 & 0.749 & 0.808 \\
LGBM & Yes & 0.820 (0.750--0.885) & 0.678 & 0.712 & 0.732 & 0.792 \\
\bottomrule
\end{tabular}
\end{table}

Adding the discretized pacing features to the topic, coverage, trajectory, and continuous temporal-acoustic features does not improve classification (Table~\ref{tab:classification_session}): session-level AUC changes by between $-0.016$ (SVM) and $+0.005$ (LightGBM), accuracy and F1 decrease for both tree ensembles and increase slightly for the SVM, and all differences lie within one fold-level standard deviation; the differences were not tested for statistical significance. This is consistent with the diagnostics in Section~\ref{sec:pacing-diagnostics}: the pacing features are largely redundant with Speaking Rate and only weakly associated with the label. The best session-level configuration -- the random forest without pacing features -- reaches an accuracy of $0.685\pm0.031$, an F1 score of $0.712\pm0.033$, and an AUC of $0.738\pm0.039$; LightGBM with pacing features attains the highest session-level AUC ($0.742\pm0.030$).

To place these results in context: on the ADReSSo challenge data, black-box systems based on speech and language representations report test accuracies between 81.7\,\% and 83.1\,\%~\cite{chen2021automatic,qiao2021alzheimer,zhu2021wavbert}; Agbavor and Liang~\cite{agbavor2022predicting} report a test accuracy of 0.803 with GPT-3 text embeddings, which considerably outperformed conventional acoustic features, while concatenating both feature types gave no clear additional gain; and on the ADReSS challenge, the best system reached 89.6\,\% accuracy~\cite{yuan2020disfluencies}. Zhu et al.~\cite{heatmappaper}, whose CLIP-based image--text alignment our feature extraction builds on, report a best accuracy of 83.44\,\% for Cookie Theft picture descriptions. These results were obtained on curated, age- and gender-balanced challenge subsets or under different evaluation protocols, so none of them is a like-for-like benchmark for session- or patient-level results on the full Pitt Corpus. The present approach reaches 0.685 accuracy / 0.712 F1 at the session level and 0.746 accuracy / 0.799 F1 at the patient level (random forest without pacing features), below the 80--83\,\% range of these systems, but with features that remain directly interpretable.

\subsection{Effect of Patient-Level Aggregation}
\label{sec:patient-level}

Aggregating session-level probabilities per participant and re-applying a single, fold-tuned threshold improves 29 of 30 metric--configuration pairs relative to the session-level protocol (compare Tables~\ref{tab:classification_session} and~\ref{tab:classification_patient}). For the random forest without pacing features, accuracy rises from $0.685$ to $0.746$, F1 from $0.712$ to $0.799$, and AUC from $0.738$ to $0.819$, the largest AUC gain among the six configurations ($+0.081$; LightGBM without pacing features: $0.737\rightarrow0.814$, $+0.077$). The single exception is the sensitivity of LightGBM with pacing features ($0.593\rightarrow0.560$), whose patient-level operating point shifts towards specificity ($0.756\rightarrow0.878$). The gain in specificity varies most between configurations (from $+0.016$ to $+0.122$) and partly comes with much wider standard deviations, e.g., LightGBM without pacing features (specificity $0.689\rightarrow0.753$, an improvement, but with a standard deviation of $\pm0.232$ instead of $\pm0.110$ at the session level). This pattern is consistent with the intended effect of the aggregation: pooling probabilities across a participant's available sessions should reduce the impact of an atypical single recording (e.g., an unusually short or off-topic description) on the final decision, at the cost of a noisier per-participant estimate when a participant contributes only one or few sessions to the test fold. The best overall configuration in this study is therefore the patient-level random forest without pacing features (accuracy $0.746\pm0.025$, F1 $0.799\pm0.019$, AUC $0.819\pm0.048$), which also shows the lowest fold-level standard deviation in accuracy and F1.

\subsection{Feature Analysis and Importance}

\begin{figure}
    \centering
    \includegraphics[width=0.8\linewidth]{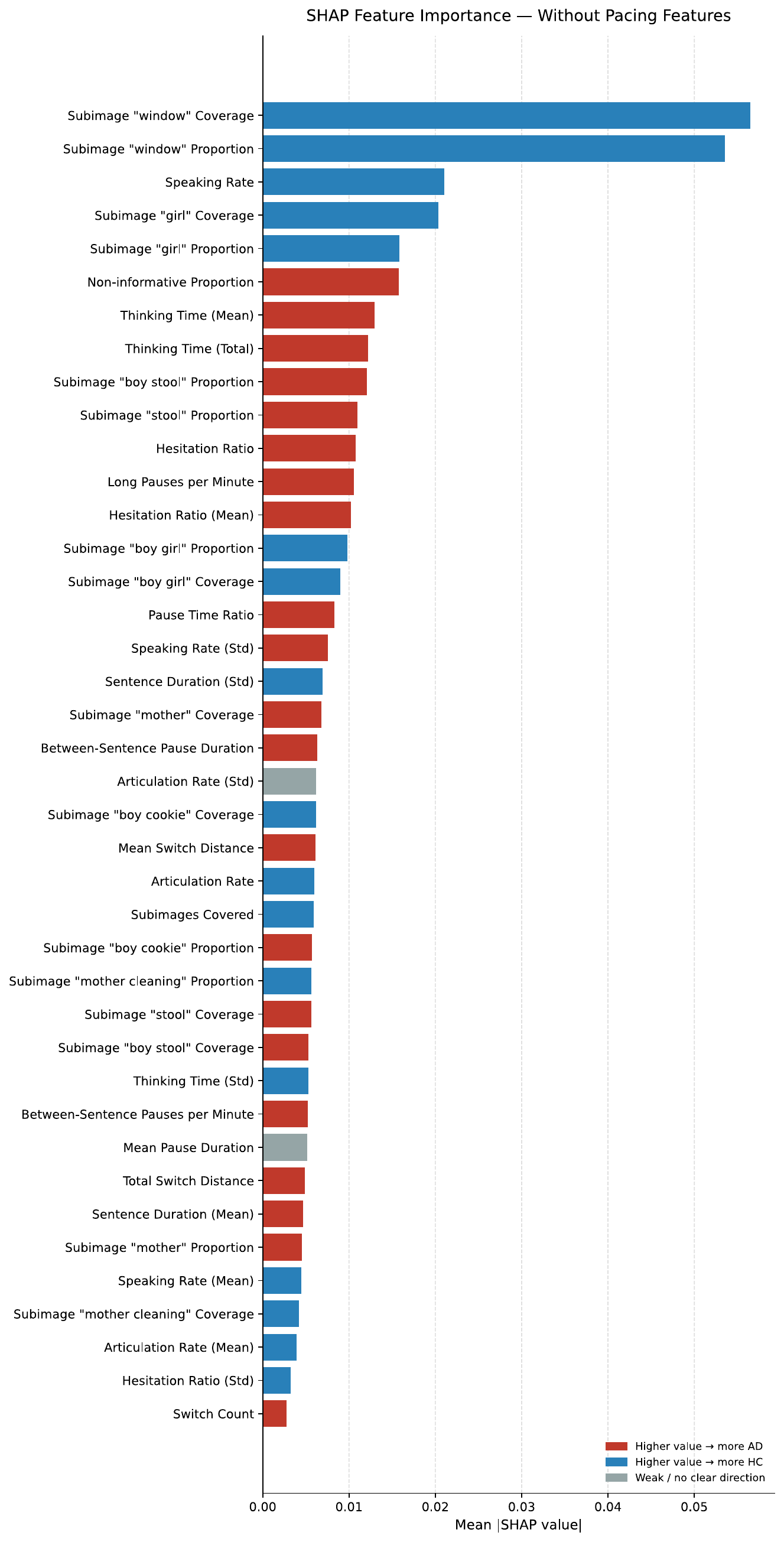}
    \caption{Random-forest SHAP feature importance (mean $|$SHAP value$|$) for the 40-feature (without-pacing) configuration. Subimage ``window'' Coverage and Subimage ``window'' Proportion dominate, each roughly 2.6 times as important as the next-ranked feature (Speaking Rate), followed by the girl coverage and proportion, the non-informative proportion, and Thinking Time; picture-content features take seven of the ten top ranks, while the trajectory features rank in the lower half.}
    \label{fig:feat_importance_noduration}
\end{figure}

\begin{figure}
    \centering
    \includegraphics[width=0.8\linewidth]{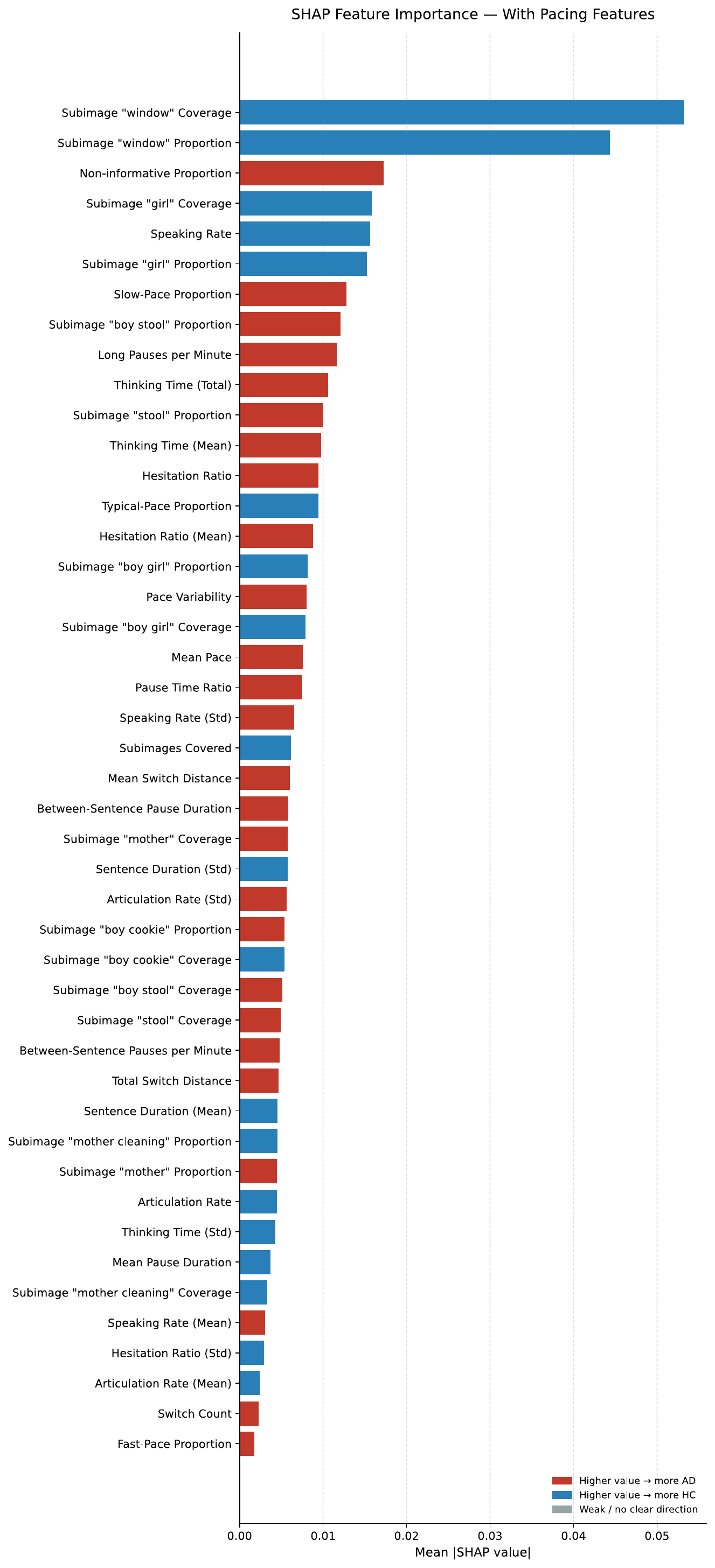}
    \caption{Random-forest SHAP feature importance (mean $|$SHAP value$|$) for the 45-feature (with-pacing) configuration. The ranking is nearly unchanged: the two window features remain at the top, followed by the non-informative proportion, the girl features, and Speaking Rate; Slow-Pace Proportion (rank 7) is the only pacing feature in the top ten, whereas Fast-Pace Proportion ranks last.}
    \label{fig:feat_importance_duration}
\end{figure}

Figures~\ref{fig:feat_importance_noduration} and~\ref{fig:feat_importance_duration} show the random-forest SHAP-based feature importances for the without-pacing and with-pacing feature sets, respectively (Section~\ref{sec:feature-importance}).

Under SHAP, picture-content features dominate the importance ranking in both configurations. Subimage ``window'' Coverage -- the strongest alignment evidence that the window and the outdoor scene were described at all -- and Subimage ``window'' Proportion are by far the most important features; higher values are associated with HC, i.e., AD participants describe the outdoor scene less often and less clearly (Section~\ref{sec:pacing-diagnostics}). References to the girl (coverage and proportion) are likewise associated with HC, whereas a higher non-informative proportion and higher stool and boy--stool proportions push predictions towards AD. Among the temporal-acoustic features, Speaking Rate, Thinking Time, Hesitation Ratio, and Long Pauses per Minute rank highest, while the trajectory features rank in the lower half (e.g., Mean Switch Distance 23rd and Switch Count 40th of 40 features). Adding the pacing features (Figure~\ref{fig:feat_importance_duration}) leaves this ranking largely unchanged: only Slow-Pace Proportion enters the top ten (rank 7, higher values associated with AD), Typical-Pace Proportion, Pace Variability, and Mean Pace follow at ranks 14--19, and Fast-Pace Proportion ranks last. Speaking Rate loses about a quarter of its attribution ($-26\,\%$) once the pacing features are added, indicating that the two carry overlapping information. The importance of the window and girl features matches the group differences in Section~\ref{sec:pacing-diagnostics}, whereas the group-level heatmaps (Section~\ref{sec:heatmap-eval}) show only modest differences; we return to this apparent contrast in Section~\ref{sec4}.

\subsection{Sentence--Image Alignment}
\label{chap:EvaluateCLIP-results}

\begin{figure}[p]
    \centering

    \includegraphics[
        width=\textwidth,
        keepaspectratio=true
    ]{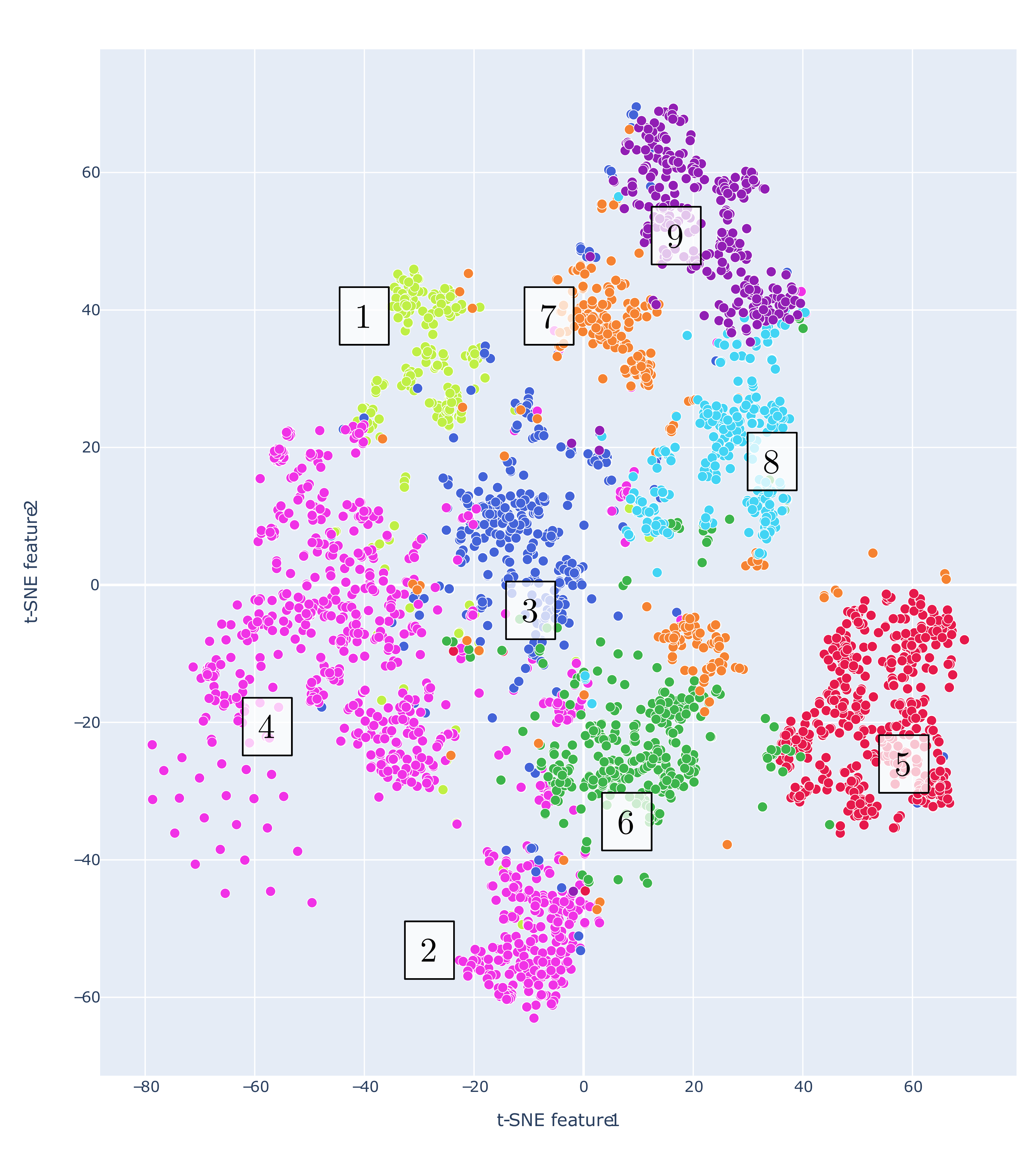}

    \caption{AD sentence embeddings clustered using $k$-means and visualized via $t$-SNE~\cite{tsne}.}
    \label{fig:EvaluateCLIPClusterPlotAD}

    \vspace{0.5cm}

    \begin{minipage}{\textwidth}
        \centering
        \scriptsize
        \begin{tabular}{c p{4cm} p{4.5cm} c c}
            \hline
            \textbf{Cluster} &
            \textbf{Topic} &
            \textbf{Subimage keywords} &
            \textbf{Sentences} &
            \textbf{Accuracy (\%)} \\
            \hline
            9 & Mother washing dishes & dishes, mother cleaning & 390 & 99.23 \\
            8 & Overflowing water and leaking sink & water, floor, mother cleaning & 325 & 98.77 \\
            5 & Boy stealing from cookie jar & boy, jar, boy cookie & 546 & 92.31 \\
            1 & View through the window & window & 266 & 59.77 \\
            6 & Boy falling from stool & boy, stool, boy stool & 386 & 50.52 \\
            7 & Kitchen scene with dishes & dishes, dish, mother cleaning & 325 & 41.85 \\
            3 & Descriptions of the girl & girl, boy girl & 420 & 30.71 \\
            2 & Meta descriptions (``I can see...'') & non-informative & 353 & \textit{excluded} \\
            4 & Non-informative artifacts (``hm'') & non-informative & 843 & \textit{excluded} \\
            \hline
        \end{tabular}

        \captionof{table}{Cluster topics, subimages, and classification accuracies, based on AD sentences, ordered by accuracy.}
        \label{tab:cluster_summaryAD}
    \end{minipage}

\end{figure}

\begin{figure}[p]
	\centering

	\includegraphics[
		width=\textwidth,
		keepaspectratio=true
	]{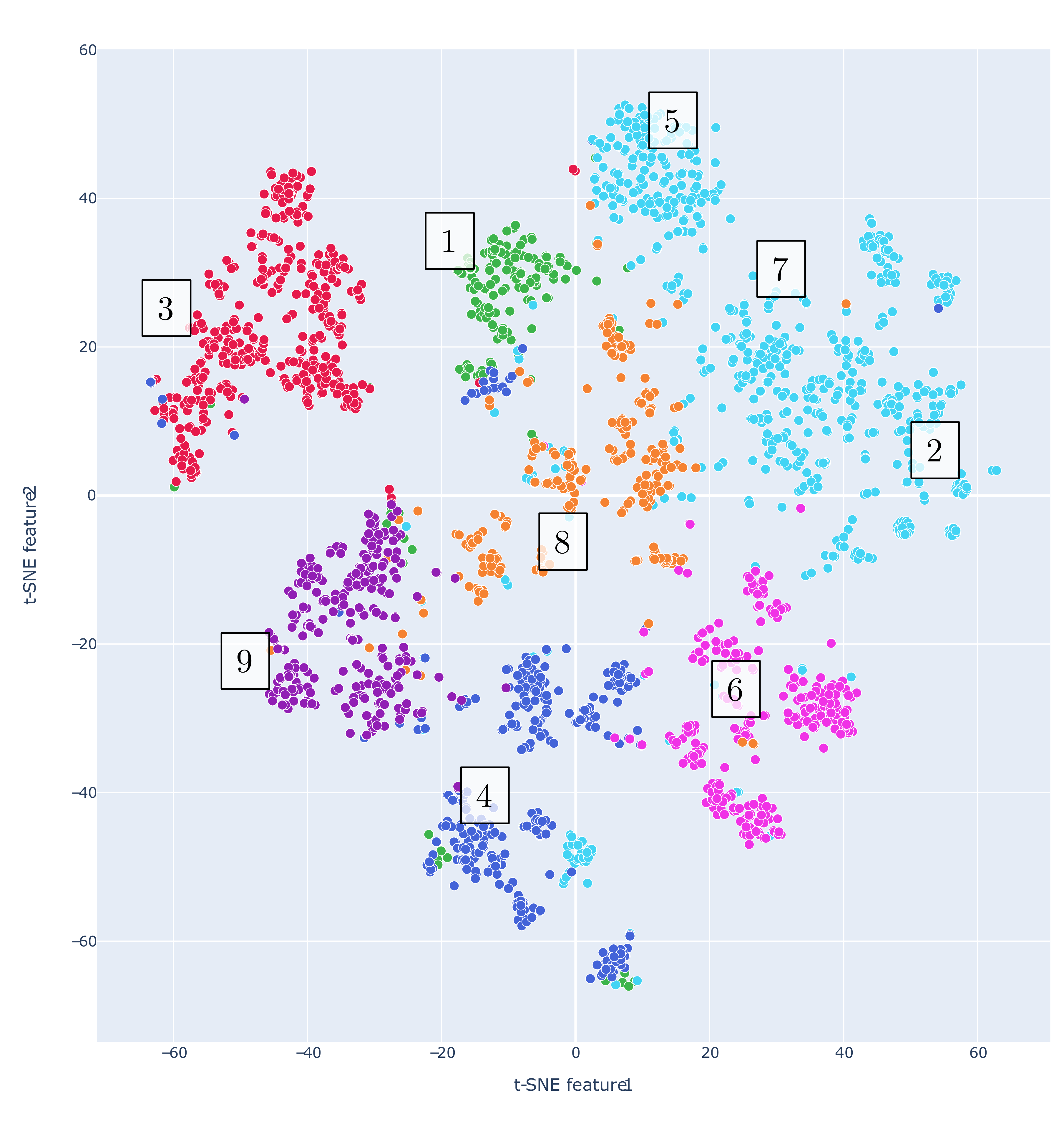}
    \setcounter{table}{8}
	\caption{HC sentence embeddings clustered using $k$-means and visualized via $t$-SNE~\cite{tsne}.}
	\label{fig:EvaluateCLIPClusterPlotHC}

	\vspace{0.5cm}

	\begin{minipage}{\textwidth}
		\centering
		\scriptsize
		\begin{tabularx}{\linewidth}{@{}c >{\raggedright\arraybackslash}X >{\raggedright\arraybackslash}X c c@{}}
			\toprule
			\textbf{Cluster} & \textbf{Topic} & \textbf{Subimages} & \textbf{Sentences} & \textbf{Accuracy (\%)} \\
			\midrule
			9 & Mother washing/drying dishes, water spilling
			  & mother, dishes, water, dish, mother cleaning
			  & 349 & 97.99 \\

			3 & Boy and girl; boy reaching for cookies from jar
			  & boy, girl, jar, boy cookie, boy stool
			  & 486 & 89.30 \\

			4 & Overflowing sink and water on the floor
			  & dishes, water, floor, mother cleaning
			  & 408 & 78.19 \\

			6 & Window view, outdoor scene, looking outside
			  & window
			  & 350 & 71.71 \\

			1 & Boy on stool, tipping and falling
			  & boy, stool, boy stool
			  & 223 & 59.64 \\

			8 & Descriptions of the girl
			  & boy girl, girl
			  & 331 & 39.88 \\

			2 & General or vague comments
			  & --
			  & 320 & \textit{excluded} \\

			5 & General comments about describing the action
			  & --
			  & 238 & \textit{excluded} \\

			7 & Disconnected or filler phrases
			  & --
			  & 397 & \textit{excluded} \\
			\bottomrule
		\end{tabularx}

		\captionof{table}{Cluster topics, subimages, and classification accuracies, based on HC sentences, ordered by accuracy.}
		\label{tab:cluster_summaryHC}
	\end{minipage}

\end{figure}

Experiments evaluated CLIP's sentence--image alignment using $k$-means clustering of sentence embeddings, separately for the AD and HC groups (Section~\ref{chap:EvaluateCLIP}; cluster plots in Figures~\ref{fig:EvaluateCLIPClusterPlotAD} and~\ref{fig:EvaluateCLIPClusterPlotHC}). Cluster-to-subimage mappings and accuracies are reported in Tables~\ref{tab:cluster_summaryAD} (AD) and~\ref{tab:cluster_summaryHC} (HC), and the most frequent misclassifications in Tables~\ref{tab:mispredictionsAD} and~\ref{tab:mispredictionsHC}.

\textbf{AD Group}
\begin{table}[h]
	\centering
	\begin{tabular*}{\textwidth}{@{}@{\extracolsep{\fill}}cccc@{}}
		\toprule
		\textbf{Cluster} & \textbf{Expected Subimages} & \textbf{Predicted Subimage} & \textbf{Count} \\
		\midrule
		3 & girl, boy girl                          & mother cleaning & 131 \\
		6 & boy, stool, boy stool                   & mother cleaning & 64 \\
		6 & boy, stool, boy stool                   & boy cookie      & 60 \\
		7 & dishes, dish, mother cleaning           & stool           & 50 \\
		3 & girl, boy girl                          & mother          & 39 \\
		3 & girl, boy girl                          & jar             & 37 \\
		6 & boy, stool, boy stool                   & boy girl        & 37 \\
		3 & girl, boy girl                          & boy stool       & 36 \\
		5 & boy, jar, boy cookie                    & boy girl        & 33 \\
		7 & dishes, dish, mother cleaning           & boy girl        & 32 \\
		\bottomrule
	\end{tabular*}
    \setcounter{table}{9}
	\caption{Most frequent mispredictions (predicted vs.\ expected subimage), based on AD sentences.}
	\label{tab:mispredictionsAD}
\end{table}

Clusters 9, 8, and 5 perform strongly (92--99\,\%), corresponding to large, clearly defined topics. Cluster 1 (outdoor/window view) reaches a moderate accuracy (59.8\,\%); its errors are spread over several subimages, none of which appears among the ten most frequent mispredictions, and only 63\,\% of its sentences contain a window- or outdoor-related word (e.g., \emph{window}, \emph{outside}, \emph{curtain}), so part of the errors reflects the topical heterogeneity of the cluster rather than misalignment. Cluster 6 (boy falling) is frequently assigned to the neighboring action subimages mother cleaning, boy--cookie, and boy--girl (50.5\,\%). Cluster 7 (kitchen scene) performs poorly due to its broad spread, with confusions mainly with the stool and the boy--girl subimage. Cluster 3 (girl descriptions) performs worst in the AD group, mainly confused with the mother (mother cleaning and mother).

\textbf{HC group}

\begin{table}[h]
\centering
\begin{tabular*}{\textwidth}{@{}@{\extracolsep{\fill}}cccc@{}}
\toprule
\textbf{Cluster} & \textbf{Expected Subimages} & \textbf{Predicted} & \textbf{Count} \\
\midrule
8 & boy girl, girl                        & mother cleaning & 121 \\
3 & boy, girl, jar, boy cookie, boy stool & boy girl        & 46 \\
1 & boy, stool, boy stool                 & boy girl        & 39 \\
1 & boy, stool, boy stool                 & mother cleaning & 35 \\
4 & dishes, water, floor, mother cleaning & boy stool       & 28 \\
8 & boy girl, girl                        & mother          & 26 \\
4 & dishes, water, floor, mother cleaning & cabinet         & 22 \\
6 & window                                & cabinet         & 20 \\
6 & window                                & floor           & 18 \\
6 & window                                & water           & 15 \\
\bottomrule
\end{tabular*}
\setcounter{table}{10}
\caption{Most frequent mispredictions (predicted vs.\ expected subimage), based on HC sentences.}
\label{tab:mispredictionsHC}
\end{table}

Clusters 9 and 3 (large, dominant clusters) perform very well, and cluster 4 (overflowing sink) performs well (78.2\,\%), with occasional confusions with the boy--stool and cabinet subimages. Cluster 6 (window/outdoor) reaches 71.7\,\%, higher than in the AD group; its errors are spread over the cabinet, floor, and water subimages, and 80\,\% of its sentences contain a window- or outdoor-related word. Cluster 1 (boy falling) shows moderate accuracy (59.6\,\%), mixed up with the boy--girl and mother-cleaning subimages due to action overlap. Cluster 8 (girl) performs worst (39.9\,\%) and is mostly assigned to the mother, worsened by its small, vague nature.

\textbf{Overall observations.} Actions are recognized reliably: the mother-cleaning subimage performs consistently well in both groups. Girl/mother confusion is the most frequent error in both groups (131 and 121 sentences of the girl clusters assigned to mother cleaning), and the girl is more often mistaken for the mother than vice versa, since the mother-cleaning subimage is well identified. The outdoor window scene is aligned moderately well (59.8\,\% AD, 71.7\,\% HC), with no clear alternative label capturing the confusion; part of these errors stems from window clusters that also contain sentences without window-related content. The boy--stool cluster is often assigned to the neighboring action subimages (boy--cookie, boy--girl, mother cleaning) due to visual overlap. Clusters that are already difficult show lower accuracies in the AD group than in HC (window 59.8 vs.\ 71.7\,\%, boy--stool 50.5 vs.\ 59.6\,\%, girl 30.7 vs.\ 39.9\,\%), while simple, clearly defined topics show minimal AD/HC differences. Several clusters consist almost exclusively of non-content-related material (fillers and meta comments), which supports excluding non-informative sentences from the topic features and heatmaps via the confidence threshold. Overall, CLIP demonstrates solid performance in assigning subimages to thematic clusters in the Cookie Theft picture, aided by the relatively low visual complexity of the scene and the presence of clear, image-relevant keywords in most sentences; the main remaining challenges are the girl/mother confusion, semantic overlap between neighboring action subimages (e.g., boy--stool/boy--cookie/boy--girl), and the only moderately aligned outdoor/window region.

\subsection{Group-specific Heatmaps}
\label{sec:heatmap-eval}

\begin{figure}[h]
	\centering
	\begin{minipage}{0.48\textwidth}
		\centering
		\includegraphics[width=\textwidth, keepaspectratio=true]{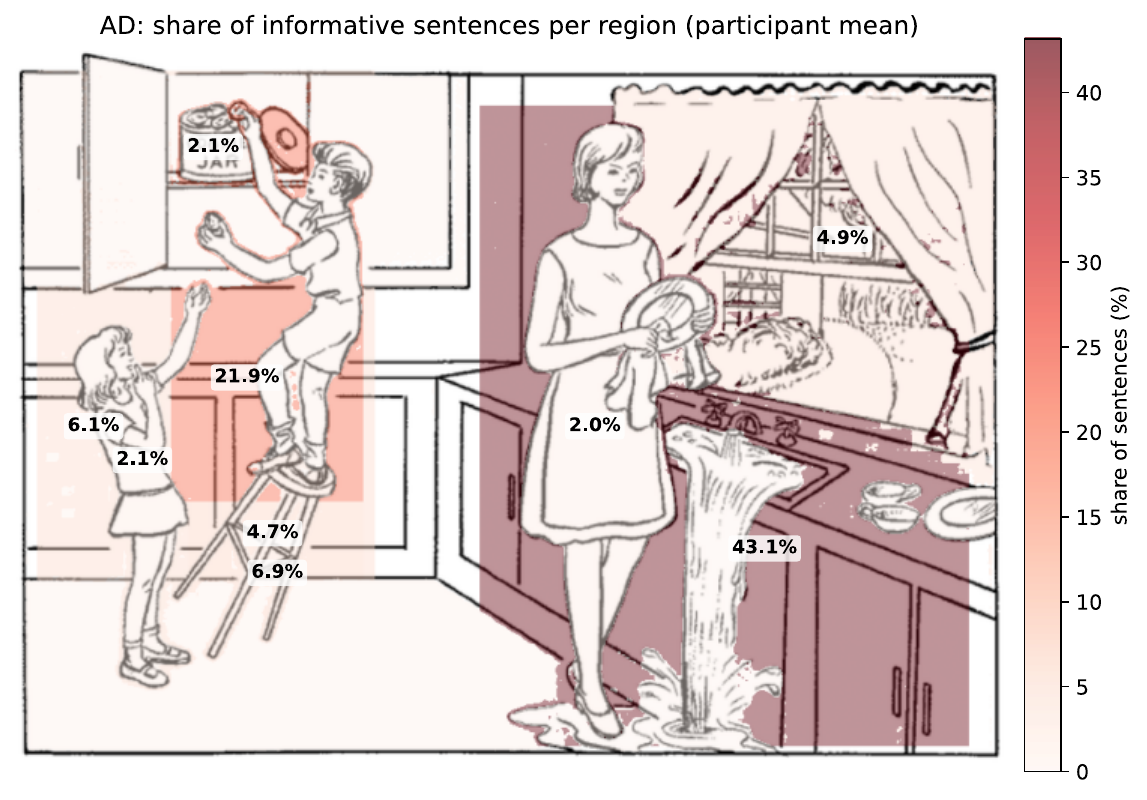}
		\caption{Group heatmap of the AD participants ($n=193$): mean share of confidently aligned sentences per region (\%). Common color scale with Figure~\ref{fig:heatmap_shares_HC}; labels for regions with a share of at least 2\,\%.}
		\label{fig:heatmap_shares_AD}
	\end{minipage}
	\hfill
	\begin{minipage}{0.48\textwidth}
		\centering
		\includegraphics[width=\textwidth, keepaspectratio=true]{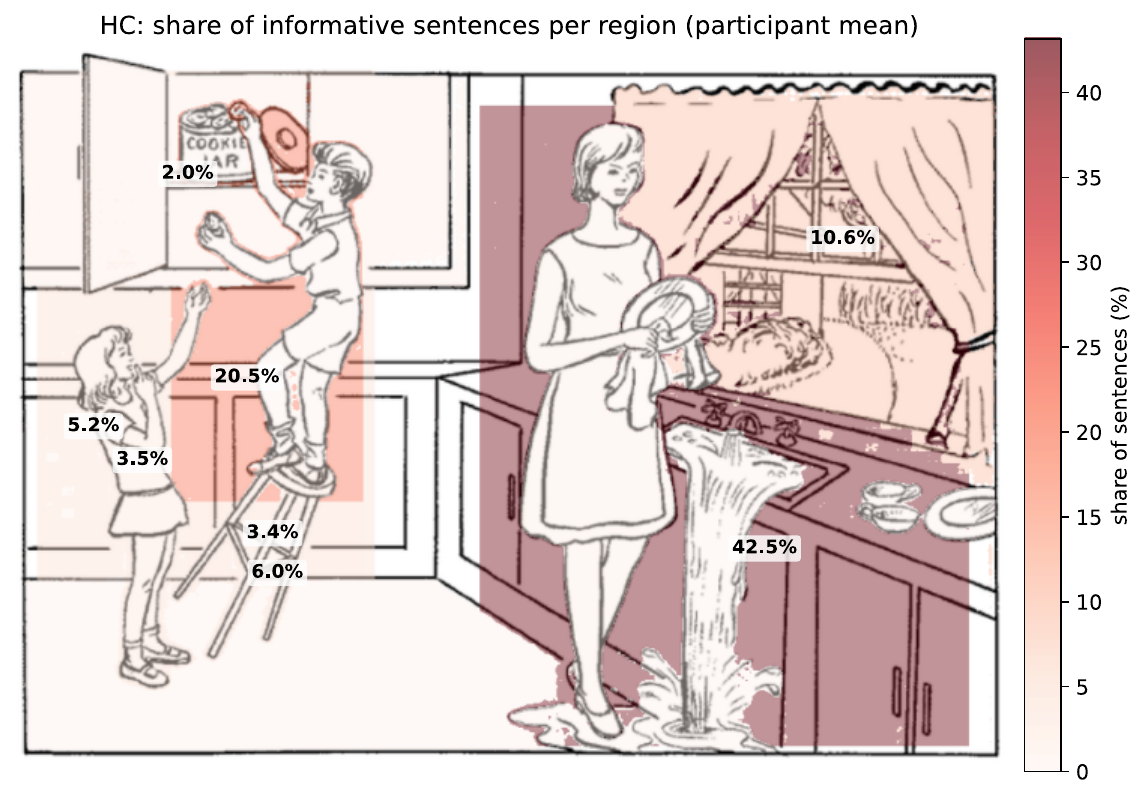}
		\caption{Group heatmap of the HC participants ($n=98$): mean share of confidently aligned sentences per region (\%). Common color scale with Figure~\ref{fig:heatmap_shares_AD}; labels for regions with a share of at least 2\,\%.}
		\label{fig:heatmap_shares_HC}
	\end{minipage}
\end{figure}

Figures~\ref{fig:heatmap_shares_AD} and~\ref{fig:heatmap_shares_HC} show the group-specific (AD, HC) heatmaps, i.e., the participant-averaged share of confidently aligned sentences per region (Section~\ref{sec:HeatmapGeneration}).

\begin{figure}[h]
	\centering
	\includegraphics[width=0.8\textwidth, keepaspectratio=true]{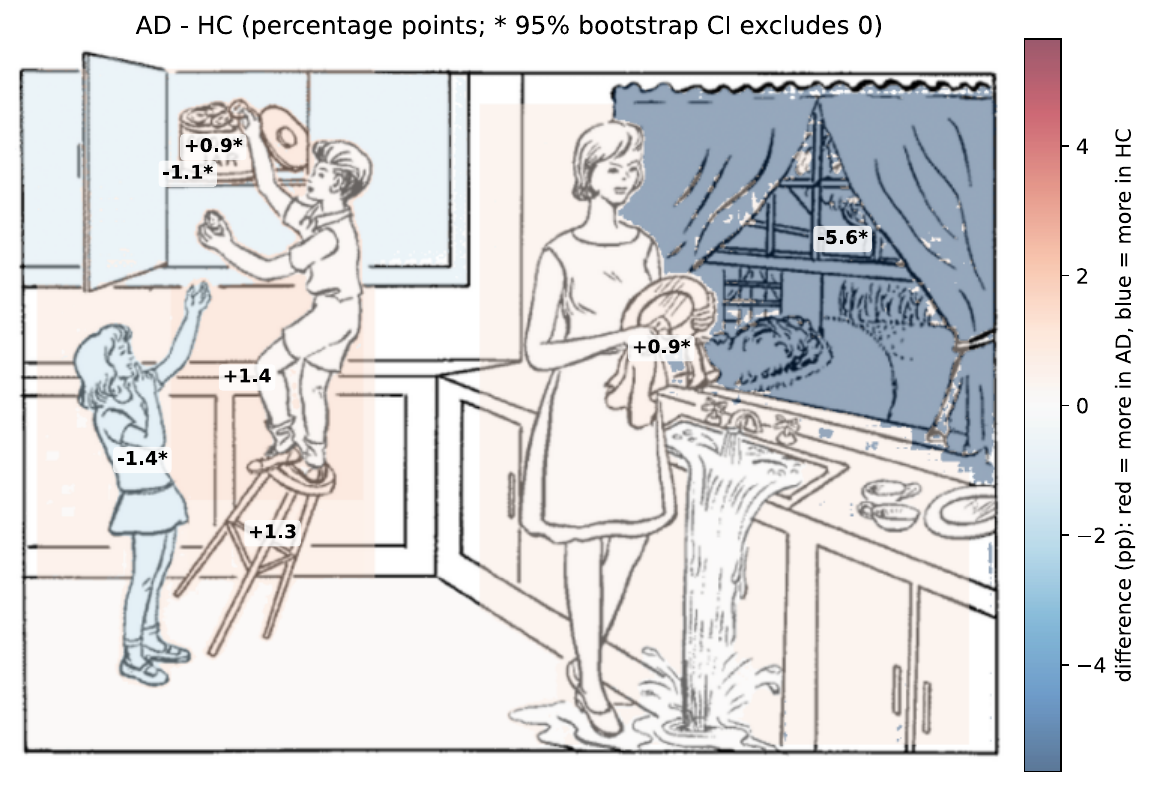}
	\caption{Difference heatmap: share of confidently aligned sentences per region (participant means), AD minus HC, in percentage points (red: higher in AD; blue: higher in HC). Object subimages are drawn on top of the action regions; labels mark regions with an absolute difference of at least one percentage point or a 95\,\% participant-bootstrap confidence interval excluding zero ($^{*}$). 193 AD and 98 HC participants.}
	\label{fig:heatmap_difference}
\end{figure}

Both heatmaps are dominated by the same central regions, above all the mother-cleaning and boy--cookie actions, which account for about 43\,\% and 21\,\% of the confidently aligned sentences in both groups. The difference heatmap (Figure~\ref{fig:heatmap_difference}; Section~\ref{sec:HeatmapGeneration}) shows where the groups nevertheless differ: HC participants devote a clearly larger share of their sentences to the window and the outdoor scene (10.6\,\% vs.\ 4.9\,\%; difference $-5.6$ percentage points, 95\,\% CI $[-7.3, -4.1]$), to the girl ($-1.4$, CI $[-2.4, -0.5]$), and to the cabinet ($-1.1$, CI $[-1.8, -0.5]$), whereas AD participants refer slightly more often to the cookie jar ($+0.9$, CI $[0.2, 1.7]$) and the dish ($+0.9$, CI $[0.3, 1.5]$). The shares of the two dominant actions do not differ between the groups (mother cleaning $+0.6$, CI $[-1.9, 3.2]$; boy--cookie $+1.4$, CI $[-0.9, 3.6]$).

\subsection{Description Process Map Examples}
\label{sec:process-map-examples}

\begin{figure}
	\centering
	\includegraphics[width=\textwidth, keepaspectratio=true]{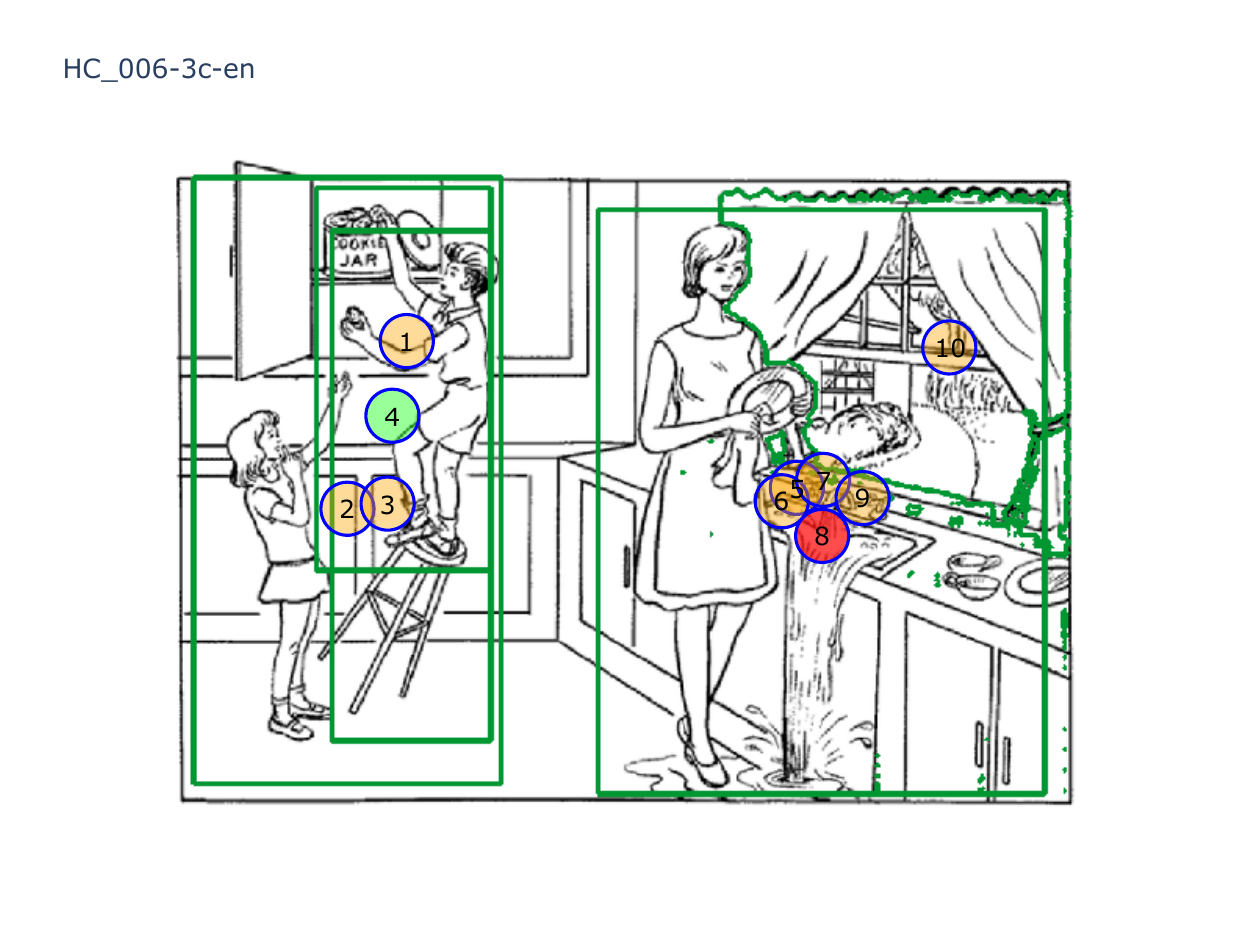}
	\caption{Description process map of an HC participant with no cognitive impairment. Numbers give the position of each sentence in the description (gaps mark non-informative sentences); circle colors give the pace of the sentence (green: fast, $<0.21$\,s/word; orange: typical; red: slow, $\geq0.50$\,s/word). Green contours mark mentioned subimages; red boxes mark actions that were not described.}
	\label{fig:ProcedureAnalysisHC}
\end{figure}

\begin{figure}
	\centering
	\includegraphics[width=\textwidth, keepaspectratio=true]{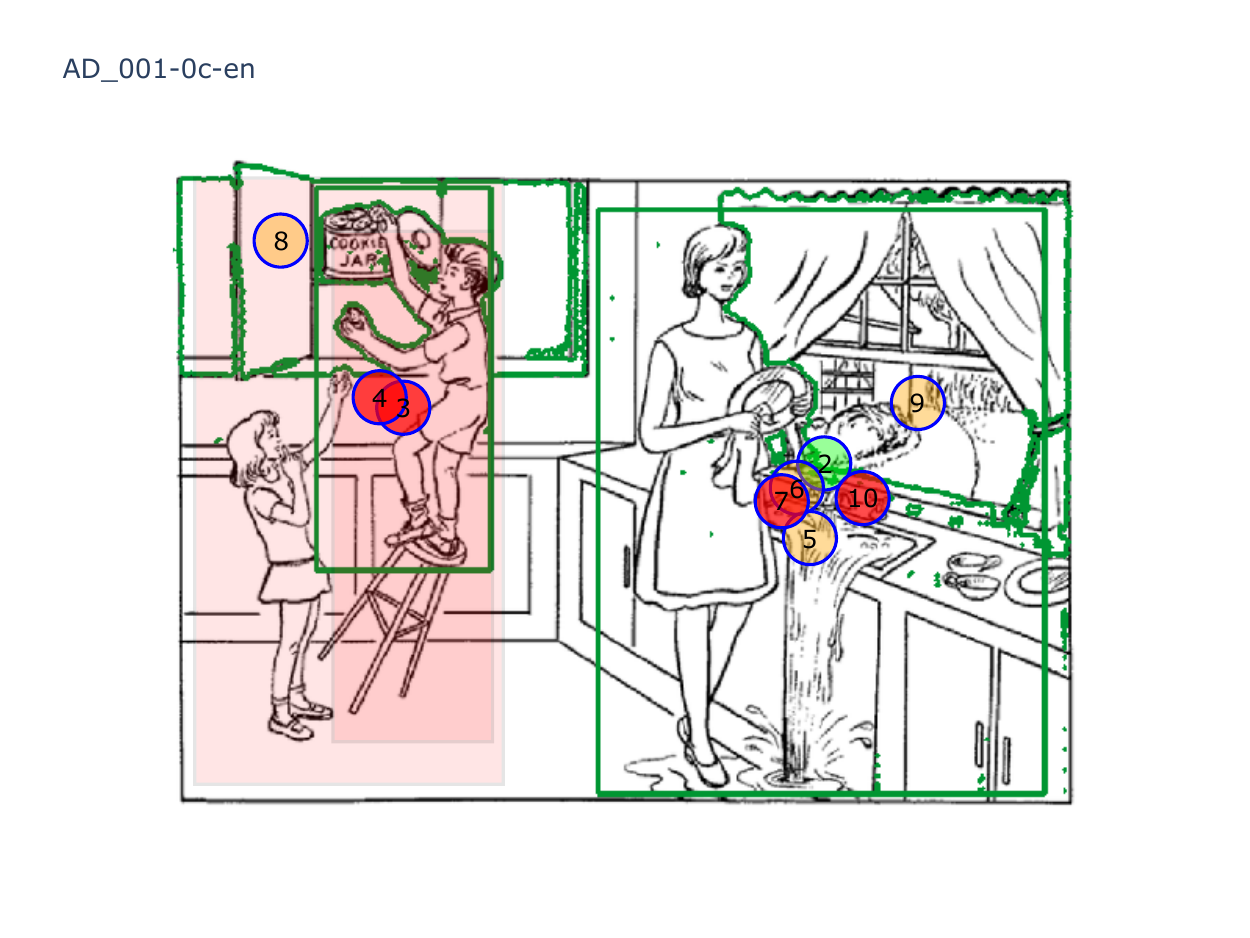}
	\caption{Description process map of an AD participant with mild dementia. Symbols and colors as in Figure~\ref{fig:ProcedureAnalysisHC}.}
	\label{fig:ProcedureAnalysisADbetter}
\end{figure}

\begin{figure}
	\centering
	\includegraphics[width=\textwidth, keepaspectratio=true]{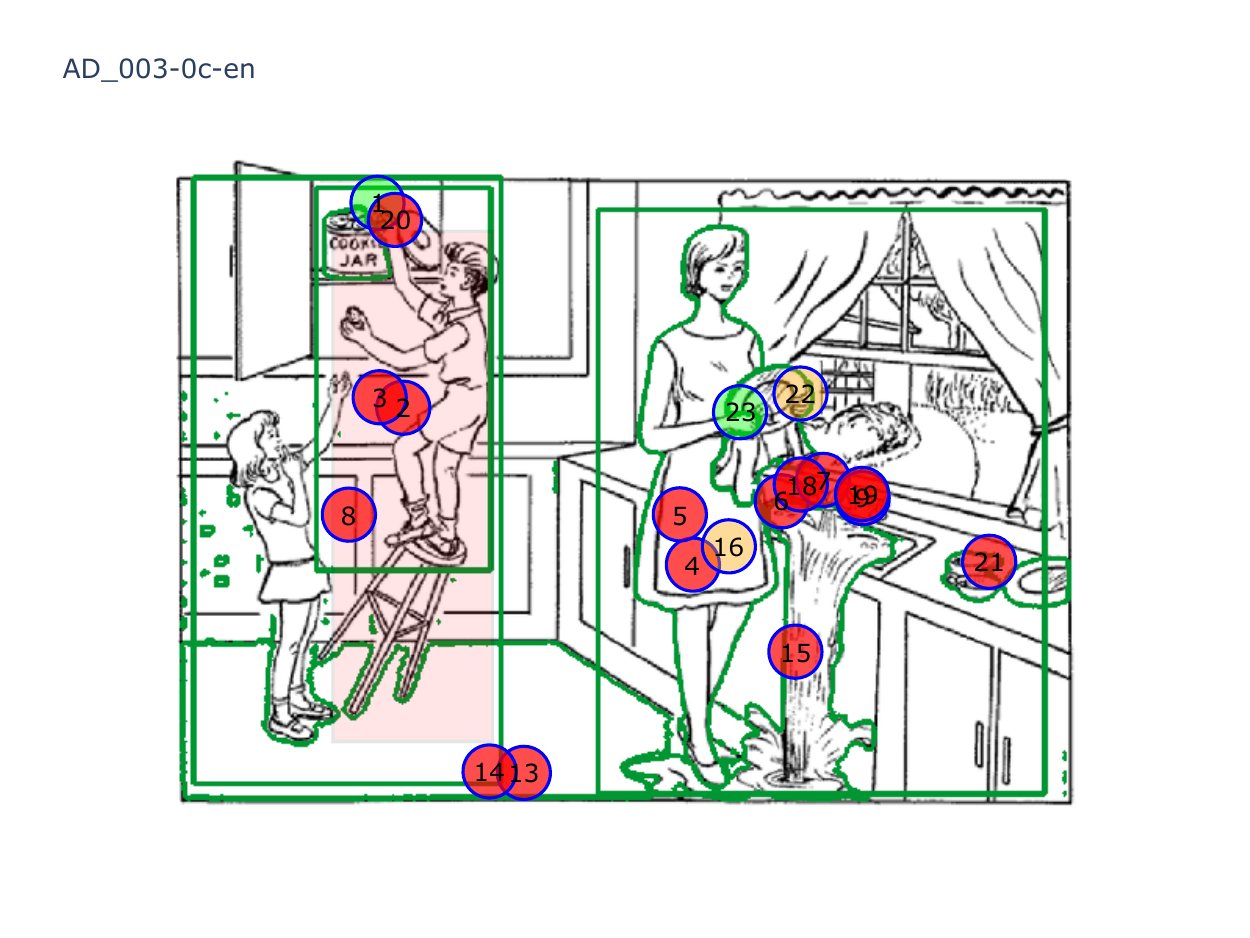}
	\caption{Description process map of an AD participant with more severe dementia. Symbols and colors as in Figure~\ref{fig:ProcedureAnalysisHC}.}
	\label{fig:ProcedureAnalysisADsev}
\end{figure}

Figures~\ref{fig:ProcedureAnalysisHC}--\ref{fig:ProcedureAnalysisADsev} show description-process maps for three illustrative sessions spanning different levels of cognitive impairment: one HC session and two sessions from the AD group, one with mild and one with more severe dementia.

\textbf{Healthy control.} In the HC case, only a few sentences (10) were produced, all of which were aligned to a subimage. The description moves from the boy taking cookies, the interaction between the boy and the girl, and the boy on the stool to the mother doing the dishes (five consecutive sentences) and ends with the view through the window; all four actions are covered. Sentence pacing is mostly typical, with one fast (\#4) and one slow sentence (\#8).

\textbf{Mild AD.} The participant with mild dementia also produced 10 sentences, one of which (\#1) is non-informative. Most sentences focus on the mother doing the dishes; the boy taking cookies, the cabinet, and the window are mentioned briefly. The girl, the interaction between the boy and the girl, and the boy on the stool are not described. Sentence pacing is split between the typical and the slow range (four typical, four slow, one fast sentence).

\textbf{More severe AD.} The map of the more severe AD case shows numerous circular markers (pins) spread around the mother and the cookie jar, reflecting the participant's use of 23 sentences, four of which (\#10--12 and \#17) are non-informative. The description repeatedly returns to the mother, the dishes, and the overflowing water and mentions the cookie jar twice, whereas the girl, the stool, and the window are omitted and the interaction between the boy and the girl is mentioned only once. Most sentences (15 of the 19 aligned ones) fall into the slow-pace category.

\section{Discussion}\label{sec4}
The aim of this study was to identify disease-related features based on pragmatic and temporal-acoustic markers from picture descriptions of the Cookie Theft picture, classify these features and subsequently analyze them using visualizations and statistical methods. The findings are discussed in the following subsections.

\subsection{Classification Results}

Adding the discretized pacing features to the topic, coverage, trajectory, and continuous temporal-acoustic features does not improve classification at either level (Sections~\ref{sec:classification-results} and~\ref{sec:patient-level}). The pacing features are largely redundant with Speaking Rate and only weakly associated with the diagnosis (Section~\ref{sec:pacing-diagnostics}); we therefore regard them as a visualization aid for the description-process maps rather than as an additional discriminative marker. Among classifiers, the random forest performs best and most stably: it attains the highest session-level accuracy and F1 and the highest accuracy, F1, and AUC at the patient level, whereas the SVM, which the grid search consistently reduced to a strongly regularized linear model, performs worst. Patient-level aggregation of session probabilities via a fold-tuned Youden's-$J$ threshold provides a consistent additional gain (29 of 30 metric pairs; Section~\ref{sec:patient-level}), most notably in F1 and AUC. The best configuration -- the random forest without pacing features, aggregated per participant -- reaches an accuracy of $0.746\pm0.025$ and an F1 score of $0.799\pm0.019$. This is below the 80--83\,\% reported for black-box systems on the ADReSSo challenge data~\cite{chen2021automatic,qiao2021alzheimer,zhu2021wavbert} and for the CLIP-based approach of Zhu et al.~\cite{heatmappaper}, and well below the best ADReSS system (89.6\,\%~\cite{yuan2020disfluencies}); since these systems were evaluated on curated, age- and gender-balanced subsets or under different protocols, the comparison should be read as indicative rather than a like-for-like benchmark. In exchange for this gap, the features of the present approach describe directly which parts of the picture a participant addressed or omitted.

\subsection{Feature Relevance and Redundancy}
The feature-importance analysis (Section~\ref{sec:feature-importance}) shows that picture-content features account for most of the random forest's SHAP-attributed discriminative capacity, led by the coverage and proportion of the window and outdoor scene, followed by references to the girl, the non-informative proportion, and rate- and pause-based temporal-acoustic features (Figures~\ref{fig:feat_importance_noduration}~and~\ref{fig:feat_importance_duration}). The trajectory features, i.e., the order in which regions are described, rank in the lower half, and the discretized pacing features add little beyond Speaking Rate, with which they share their attribution.

At first sight, the dominance of content features contrasts with the group heatmaps (Figures~\ref{fig:heatmap_shares_AD} and~\ref{fig:heatmap_shares_HC}), which look similar for the AD and HC groups. These heatmaps, however, are dominated by the most frequent regions -- mother cleaning and boy--cookie account for about 43\,\% and 21\,\% of the confidently aligned sentences in both groups -- which nearly all participants describe. The difference heatmap (Figure~\ref{fig:heatmap_difference}) resolves this contrast: the groups differ in less frequent regions, above all the window (10.6\,\% vs.\ 4.9\,\% of an HC and an AD participant's sentences) and the girl (3.5\,\% vs.\ 2.1\,\%), exactly the regions whose proportion and coverage features rank highest in the SHAP analysis.

Lower reference to the window in AD is consistent with the reduced informational content of picture descriptions in AD~\cite{giles1996performance,croisile1996comparative}. The window and the outdoor scene are among the standard information units of the Cookie Theft picture~\cite{croisile1996comparative}, but they lie outside its main storyline (the cookie theft and the overflowing sink); one plausible explanation is therefore that they are among the details left out when a description becomes less detailed and less spatially anchored.
The keyword check in Section~\ref{sec:pacing-diagnostics} shows that this pattern is present in the transcripts themselves and is not an artifact of the alignment. Similarly, fewer references to the girl and to the boy--girl interaction in AD fit the omission of secondary agents and their interaction, whereas a higher non-informative proportion reflects more utterances unrelated to the depicted scene.

\subsection{CLIP Alignment and Its Effect on Explainability}

The HC embeddings produce clearer cluster plots than the AD embeddings, characterized by reduced spread and a greater number of distinct clusters, allowing for more precise topic differentiation and greater thematic diversity.

Embeddings that lie very close together in the embedding space often represent identical or highly similar words, typically filler words such as ``okay'' or ``hm'', which frequently occur in spontaneous speech and therefore result in nearly identical embeddings.

Actions are recognized particularly reliably: the subimage mother-cleaning stands out, showing consistently strong performance across both participant groups. Confusions between the mother and the girl are the most frequent error; due to the reliable identification of the mother-cleaning action, the girl is more frequently misclassified as the mother than the other way around. The scene outside the window is aligned only moderately well at the cluster level (59.8\,\% AD, 71.7\,\% HC), with no alternative subimage consistently selected instead. This cluster-level accuracy underestimates the alignment quality for the window, because the window clusters also contain sentences without window-related content: among all transcript sentences containing the word ``window'', 79\,\% are aligned to the window subimage, and 89\,\% of the sentences confidently aligned to it mention the window or the outdoor scene, so the window features used for classification capture these references reasonably well. Due to visual overlap, the boy--stool action is often confused with the neighboring action subimages boy--cookie and boy--girl.

A greater spread in the individual embeddings correlates with poorer results, as overlapping clusters lead to weaker overall clustering performance; clusters that are already challenging tend to show consistently lower scores in the AD group than in HC, while clusters with simple, clearly defined topics show minimal AD/HC differences. In addition, distinct clusters exist that contain exclusively non-content-related material, which the confidence threshold removes from the topic features and heatmaps.

Overall, CLIP demonstrates solid performance in assigning subimages to thematic clusters in the Cookie Theft picture, attributable in part to the relatively low complexity of the visual content and the fact that sentences typically contain clear, image-relevant keywords. However, in combination with sentence clustering, problems arise for embeddings that are close to neighboring clusters with similar semantic meaning.

\subsection{Heatmaps and Description Process Maps}

The group-level heatmaps and the individual-level description-process maps offer complementary views onto the same underlying features. The group heatmaps (Section~\ref{sec:heatmap-eval}) show where each group's descriptions concentrate, which is very similar for both groups, while the difference heatmap shows \emph{which} regions are described more or less often by AD participants -- the window, the girl, and the cabinet less often, the cookie jar and the dish slightly more often -- consistent with the per-session coverage features (Section~\ref{sec:pacing-diagnostics}). The three illustrative process maps (Section~\ref{sec:process-map-examples}) suggest a graded pattern in \emph{how} the description unfolds: the HC and mild-AD sessions use few sentences (10 each) and stay close to a small set of thematically central subimages, with mostly typical pacing in the HC session and typical-to-slow pacing in the mild-AD session, whereas the more severe AD session uses more than twice as many sentences (23), scatters attention more widely (mentioning the boy--girl interaction only once and producing four non-informative sentences), and shifts pacing into the slow-pace category. The process maps thus make omissions and off-scene content -- the content markers that dominate the SHAP ranking -- visible at the case level, while the pace coloring illustrates slowed production, which the classifiers already capture through the continuous rate and pause features. Three examples cannot establish a systematic trend; the maps are intended as an interpretive aid rather than as evidence.

\subsection{Limitations}
Several limitations should be considered when interpreting these results. First, all experiments were conducted on a single corpus (the Pitt Corpus); without external validation on an independent cohort, the generalizability of the model and of the observed marker patterns remains to be established. Second, classification performance, while improved by patient-level aggregation, remains below that of black-box systems evaluated on the ADReSS and ADReSSo challenge subsets (Section~\ref{sec:classification-results}), reflecting in part the deliberate emphasis on interpretability and in part the more heterogeneous, imbalanced, non-curated nature of the full Pitt Corpus used here. Third, the pipeline depends on the quality of CLIP-based sentence--image alignment; alignment errors (e.g., for visually overlapping regions such as boy-stool/boy-cookie) propagate to the downstream features and visualizations. This applies in particular to the window features, which carry the strongest signal: they are conservative, because references to the outdoor scene that are not aligned to the window subimage are missed, although a keyword check confirms that the underlying group difference is present in the transcripts (Section~\ref{sec:pacing-diagnostics}). Fourth, the temporal-acoustic features are derived from the original recordings, whose recording conditions differ between sessions; on the Pitt Corpus, the diagnosis can partly be predicted from silent segments or recording characteristics alone~\cite{liu2024cleverhans,gauder2024unreliability}, so pause-based features such as Thinking Time may partly reflect recording conditions rather than speech behavior. The most informative features of the present approach, however, are derived from the transcripts. Fifth, the analysis is performed on an imbalanced set of sessions (305 AD vs.\ 241 HC).
Sixth, all classification results stem from a single run of 5-fold cross-validation without repetition over random seeds, and no significance tests or confidence intervals were computed for the model or feature-set comparisons; since the fold-level standard deviations of several ablation comparisons overlap, the reported differences are descriptive. Seventh, for the SVM, class probabilities were obtained via sigmoid (Platt) calibration on internally cross-validated decision values, whose calibration folds are not grouped by participant; this affects only the training-side calibration used for threshold tuning, not the held-out evaluation.
Finally, labels are consensus clinical diagnoses~\cite{Becker1994}; they predate current biomarker criteria and are not biomarker-confirmed. Additionally, potential demographic confounds such as age and sex (Table~\ref{tab:demographics}) were not explicitly controlled for in the classification models. These factors motivate external validation and methodological extensions outlined below.

\section{Conclusion}
\label{sec:conclusion}
This study shows that pragmatic and temporal-acoustic markers extracted from ``Cookie Theft'' picture descriptions can support interpretable classification of Alzheimer's disease. By using vision--language models only for feature generation and performing classification with simple, transparent models -- SVM, random forest, and LightGBM -- the proposed hybrid framework reaches a patient-level accuracy of 0.746 and an F1 score of 0.799. This remains below black-box systems evaluated on curated challenge subsets, but every feature can be related to observable description behavior, and the framework additionally produces group- and individual-level visualizations. Feature-importance analysis shows that picture content -- above all whether the window/outdoor scene and the girl are described -- drives most of the classification signal, followed by rate- and pause-based temporal-acoustic features, whereas the discretized pacing features and the description trajectory add little. The central contribution is therefore not peak accuracy but interpretability: the framework makes explicit which parts of the picture a participant addresses or omits and how this relates to the diagnosis. Future work should validate the approach on independent cohorts and established benchmarks (e.g., ADReSS~\cite{adresschallenge}, ADReSSo~\cite{luz2021adresso}, the multilingual ADReSS-M challenge~\cite{luz2024adressm}, the TAUKADIAL challenge on mild cognitive impairment in Chinese and English~\cite{luz2024taukadial}, and other DementiaBank corpora~\cite{lanzi2023dementiabank}), refine the picture segmentation toward object- and action-level regions of interest, and extend the markers to longitudinal and early-stage populations, where accessible, explainable screening tools are most needed.

\begin{appendices}
\section{Subimages}
\label{chap:SubimagesAppendix}

\begin{figure}[H]
	\centering
	\begin{minipage}{0.45\textwidth}
		\includegraphics[width=\linewidth]{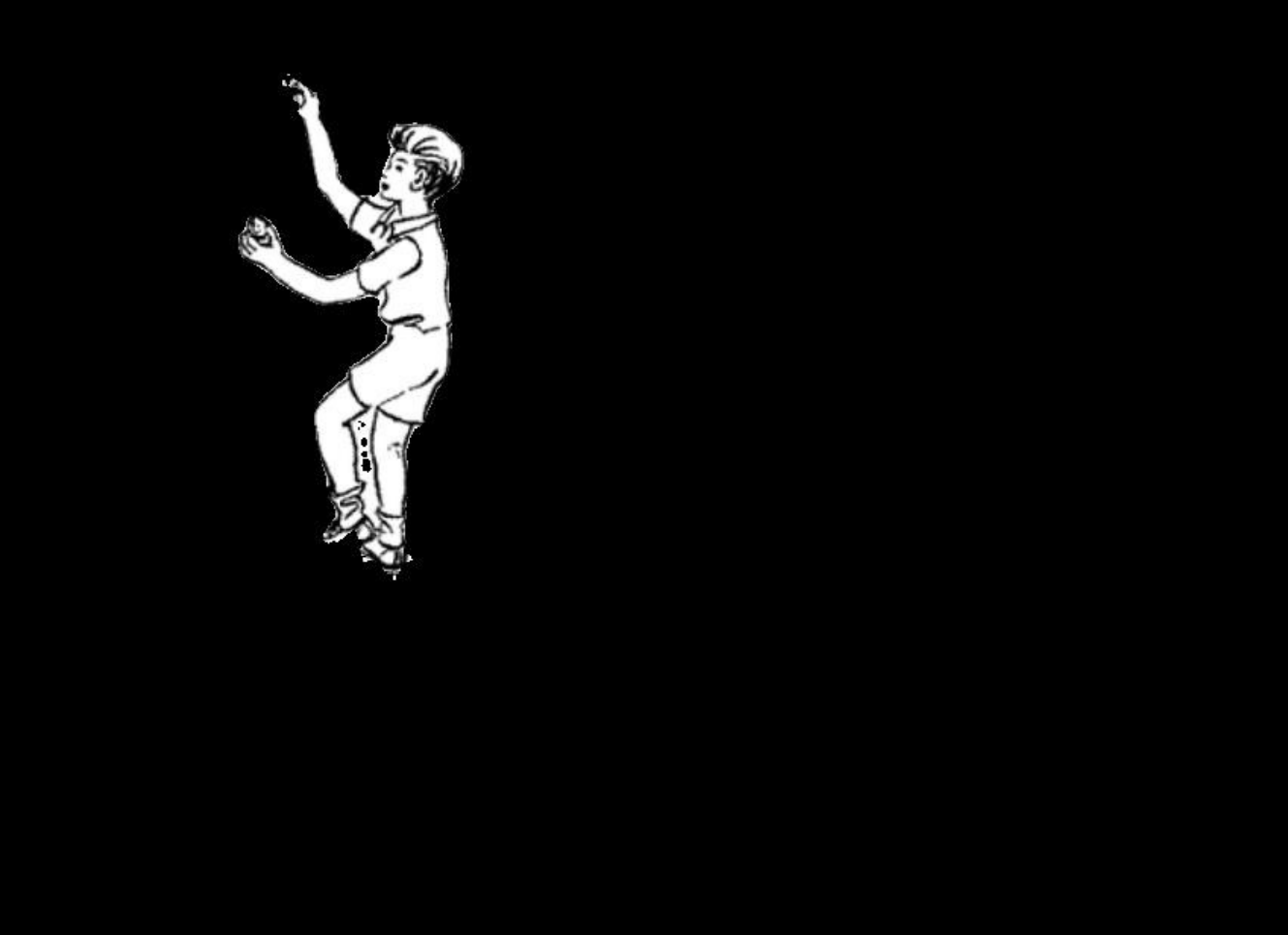}
		\caption{The ``boy'' subimage from the subimage dataset.}
		\label{fig:subimage_boy_appendix}
	\end{minipage}
	\hfill
	\begin{minipage}{0.45\textwidth}
		\includegraphics[width=\linewidth]{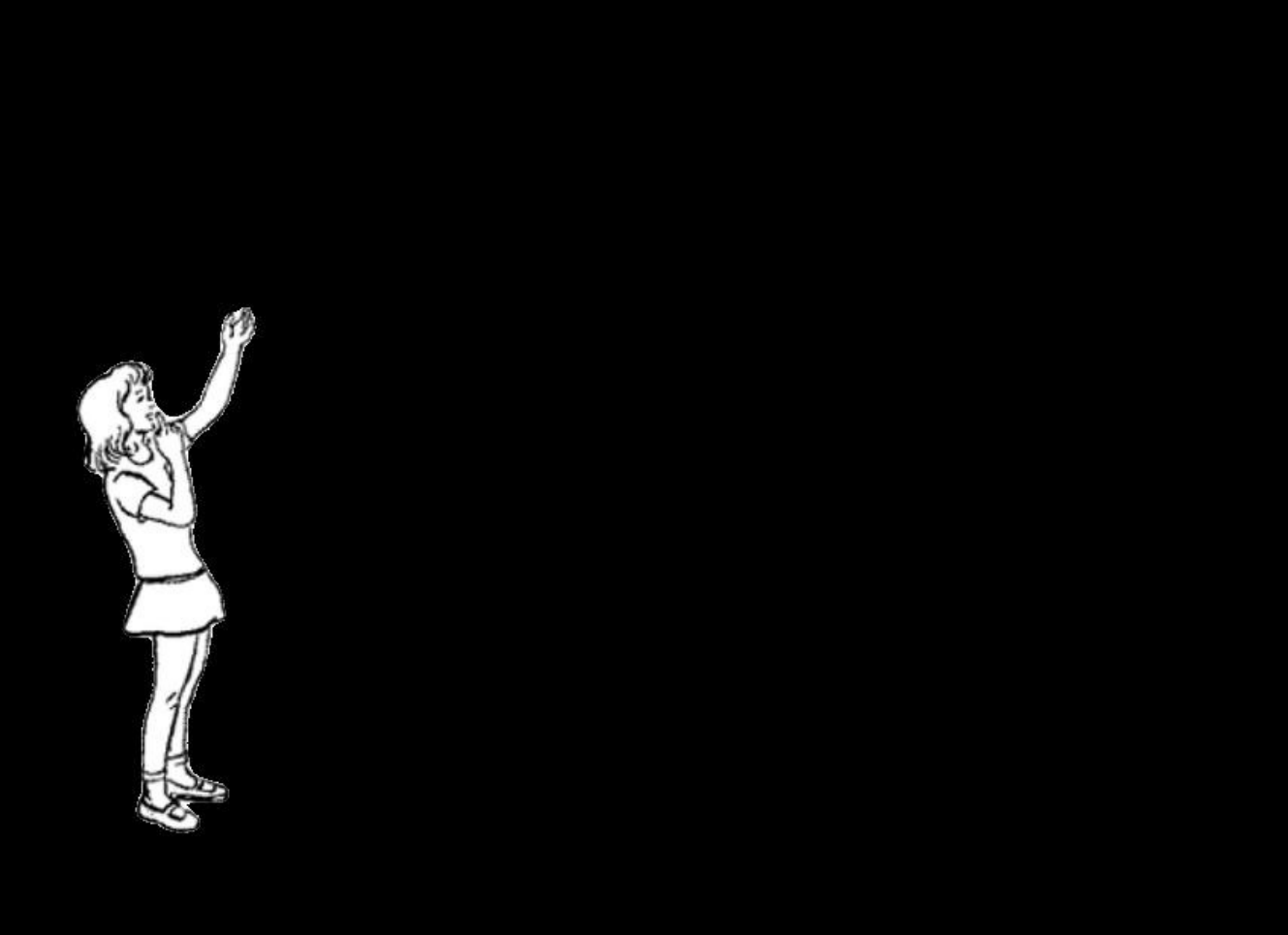}
		\caption{The ``girl'' subimage from the subimage dataset.}
		\label{fig:subimage_girl}
	\end{minipage}
\end{figure}

\begin{figure}[H]
	\centering
	\begin{minipage}{0.45\textwidth}
		\includegraphics[width=\linewidth]{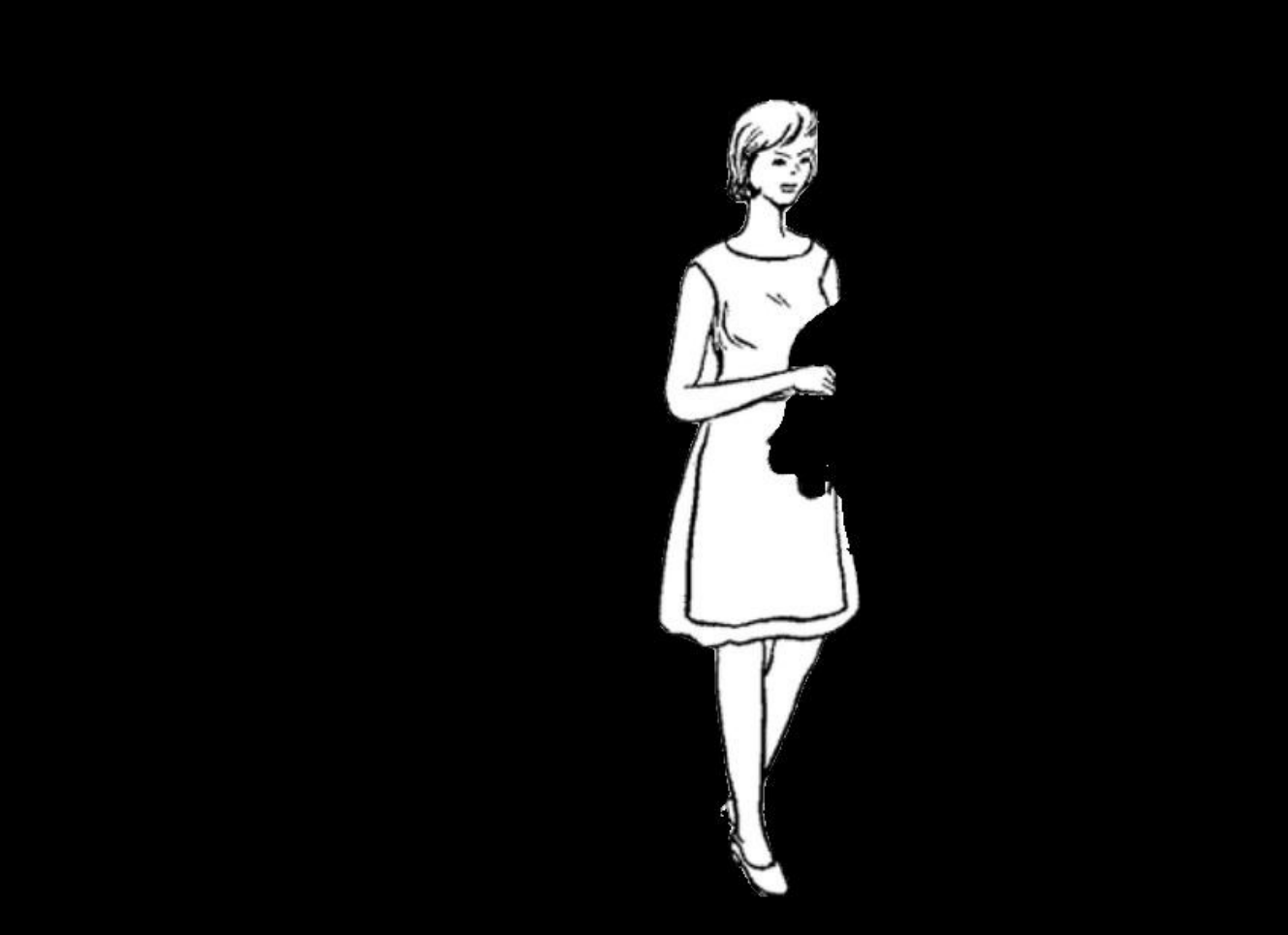}
		\caption{The ``mother'' subimage from the subimage dataset.}
		\label{fig:subimage_mother}
	\end{minipage}
	\hfill
	\begin{minipage}{0.45\textwidth}
		\includegraphics[width=\linewidth]{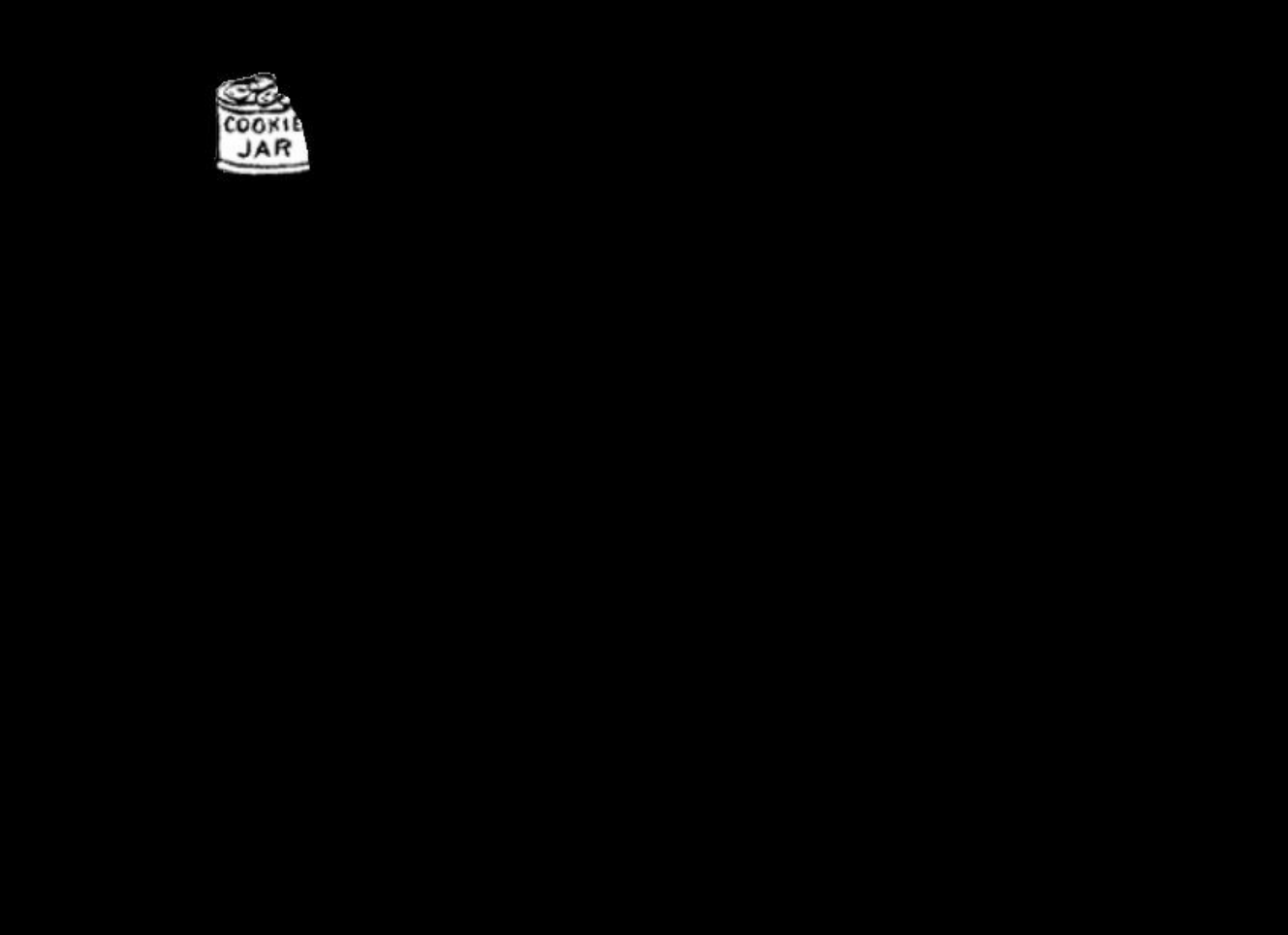}
		\caption{The ``jar'' subimage from the subimage dataset.}
		\label{fig:subimage_jar_appendix}
	\end{minipage}
\end{figure}
\begin{figure}[H]
	\centering
	\begin{minipage}{0.45\textwidth}
		\includegraphics[width=\linewidth]{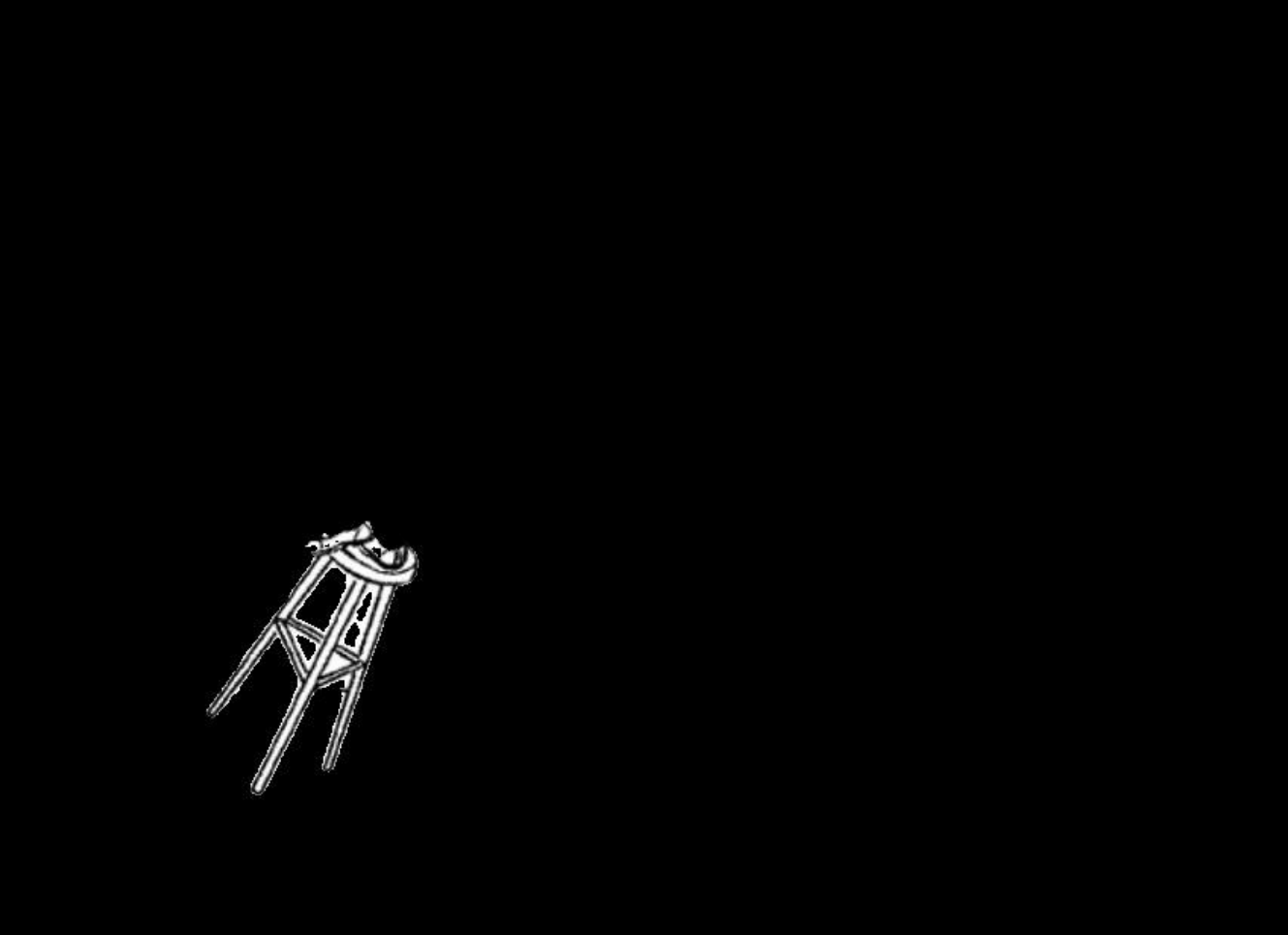}
		\caption{The ``stool'' subimage from the subimage dataset.}
		\label{fig:subimage_stool}
	\end{minipage}
	\hfill
	\begin{minipage}{0.45\textwidth}
		\includegraphics[width=\linewidth]{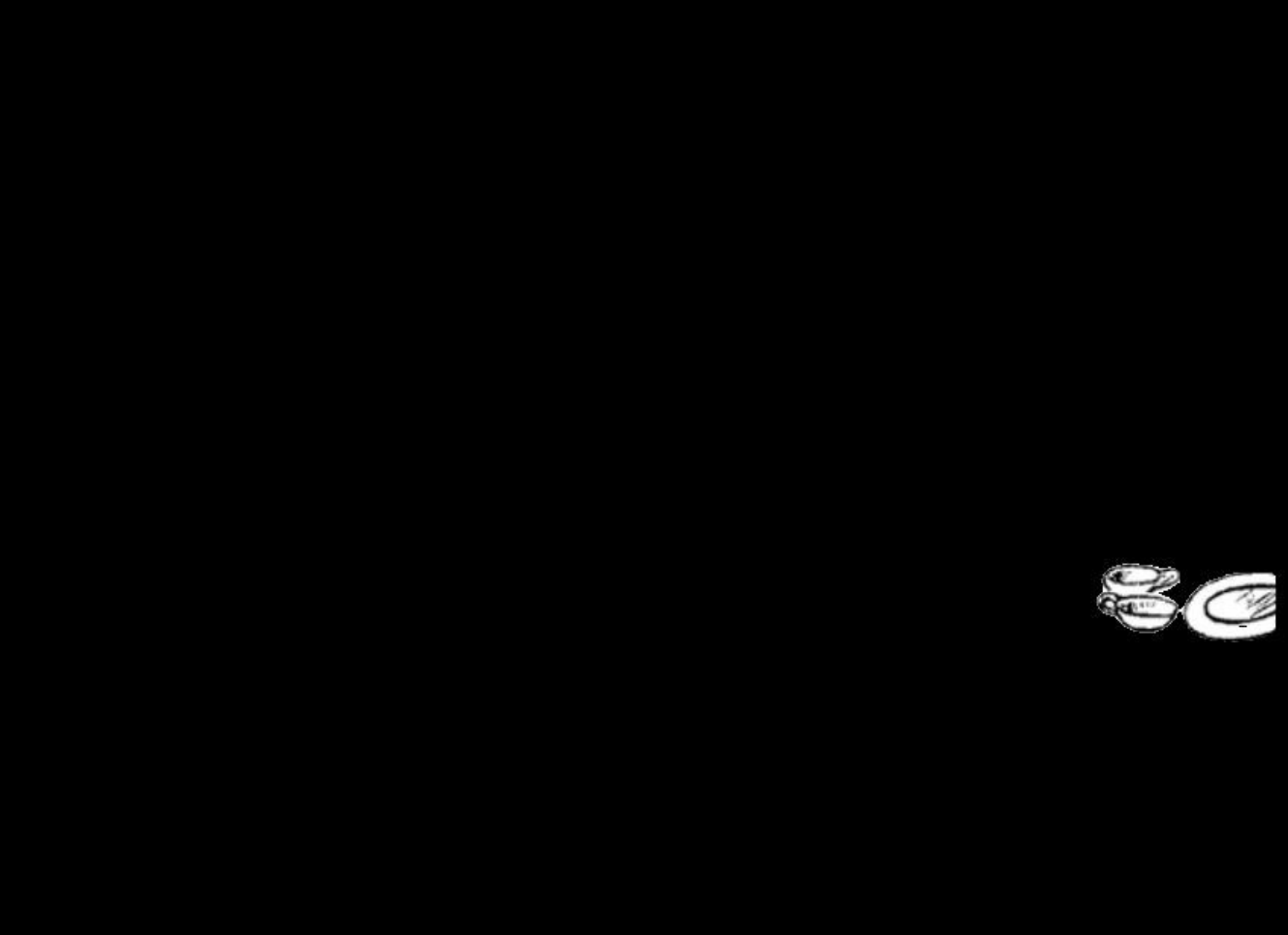}
		\caption{The ``dishes'' subimage from the subimage dataset.}
		\label{fig:subimage_dishes}
	\end{minipage}

\end{figure}

\begin{figure}[H]
	\centering
	\begin{minipage}{0.45\textwidth}
		\includegraphics[width=\linewidth]{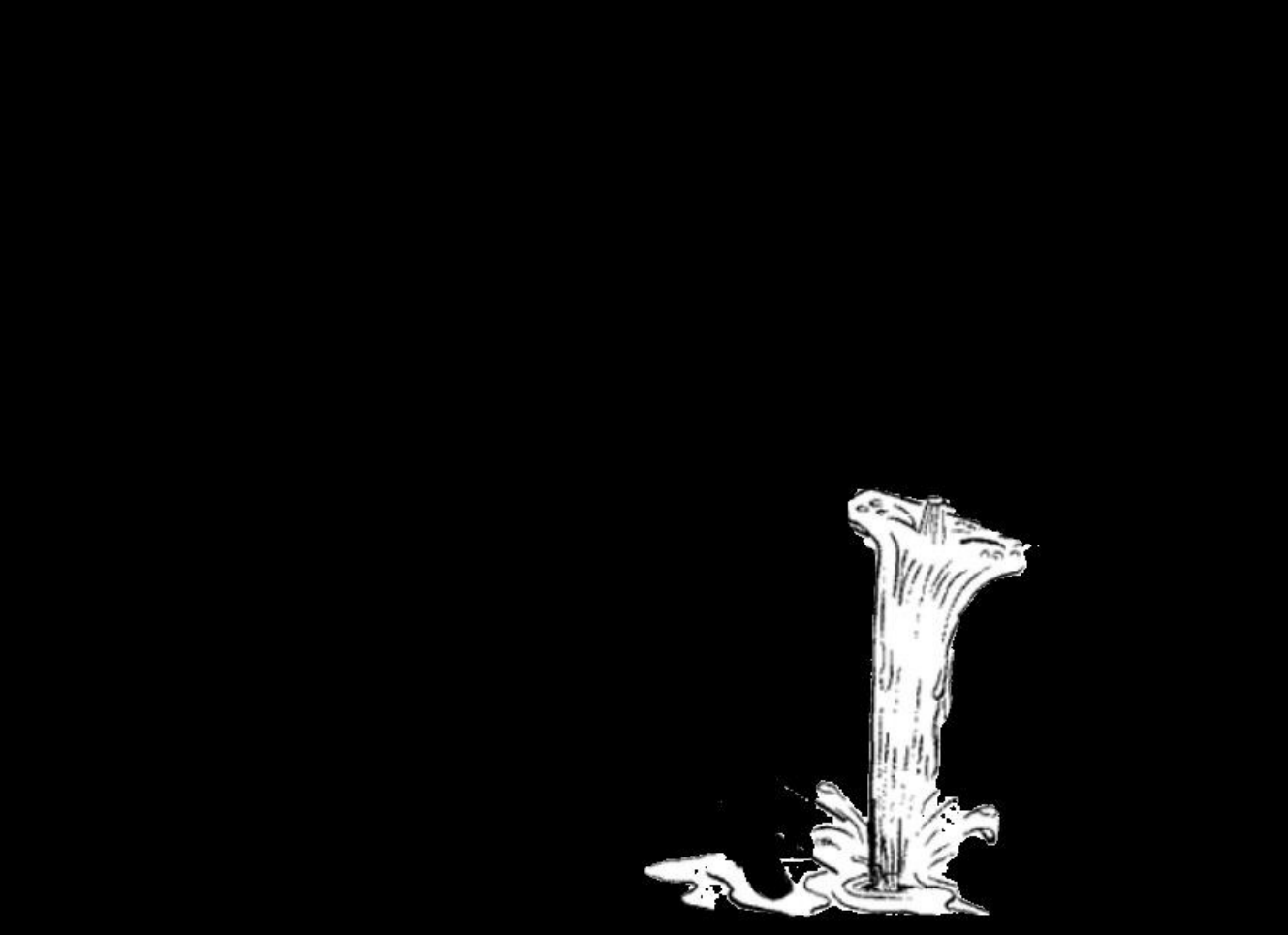}
	\caption{The ``water'' subimage from the subimage dataset.}
	\label{fig:subimage_water}
\end{minipage}
	\hfill
	\begin{minipage}{0.45\textwidth}
		\includegraphics[width=\linewidth]{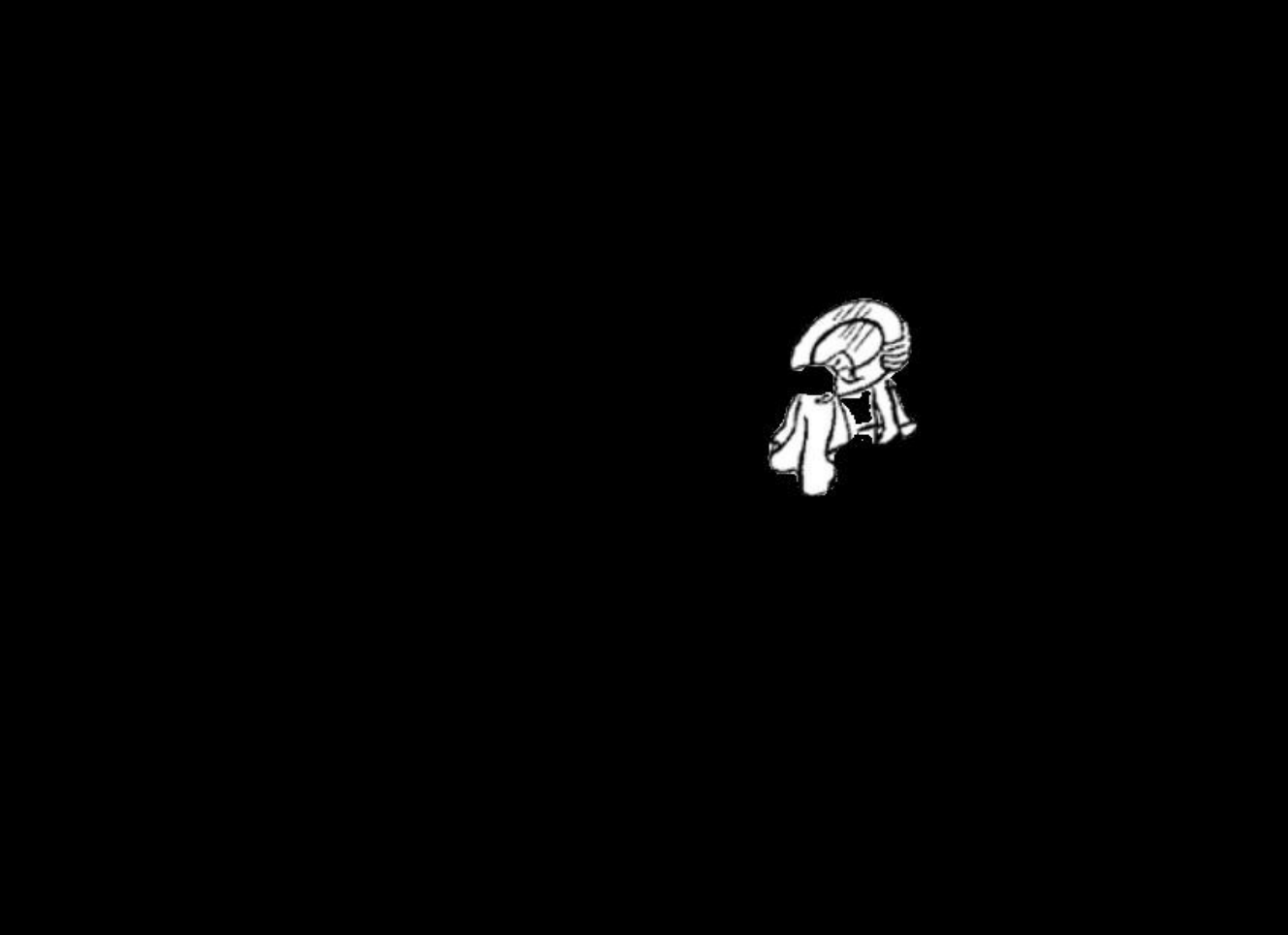}
		\caption{The ``dish'' subimage from the subimage dataset.}
		\label{fig:subimage_dish}
	\end{minipage}
	
\end{figure}

\begin{figure}[H]
	\centering
		\begin{minipage}{0.45\textwidth}
		\includegraphics[width=\linewidth]{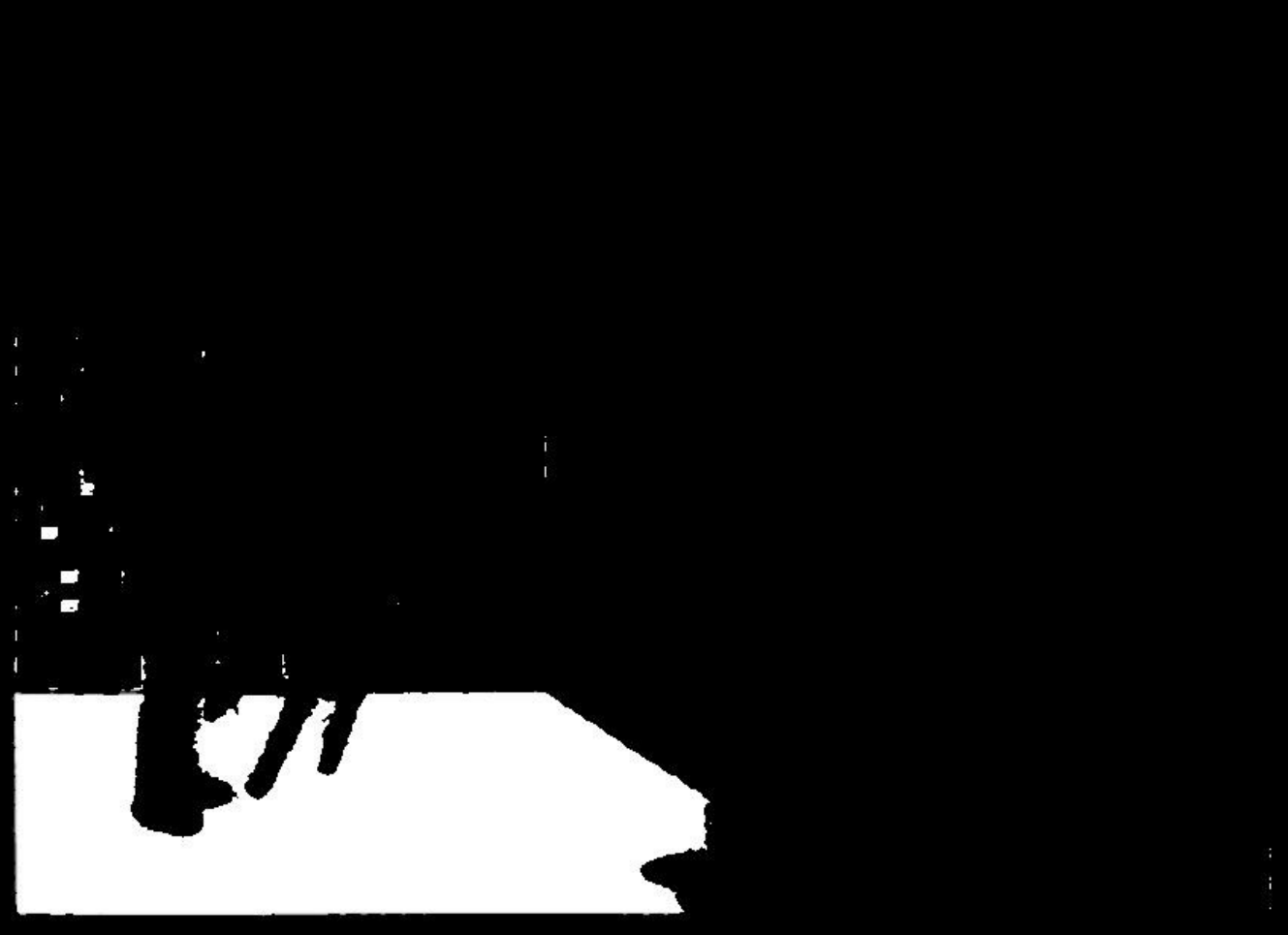}
		\caption{The ``floor'' subimage from the subimage dataset.}
		\label{fig:subimage_floor}
	\end{minipage}
	\hfill
	\begin{minipage}{0.45\textwidth}
		\includegraphics[width=\textwidth]{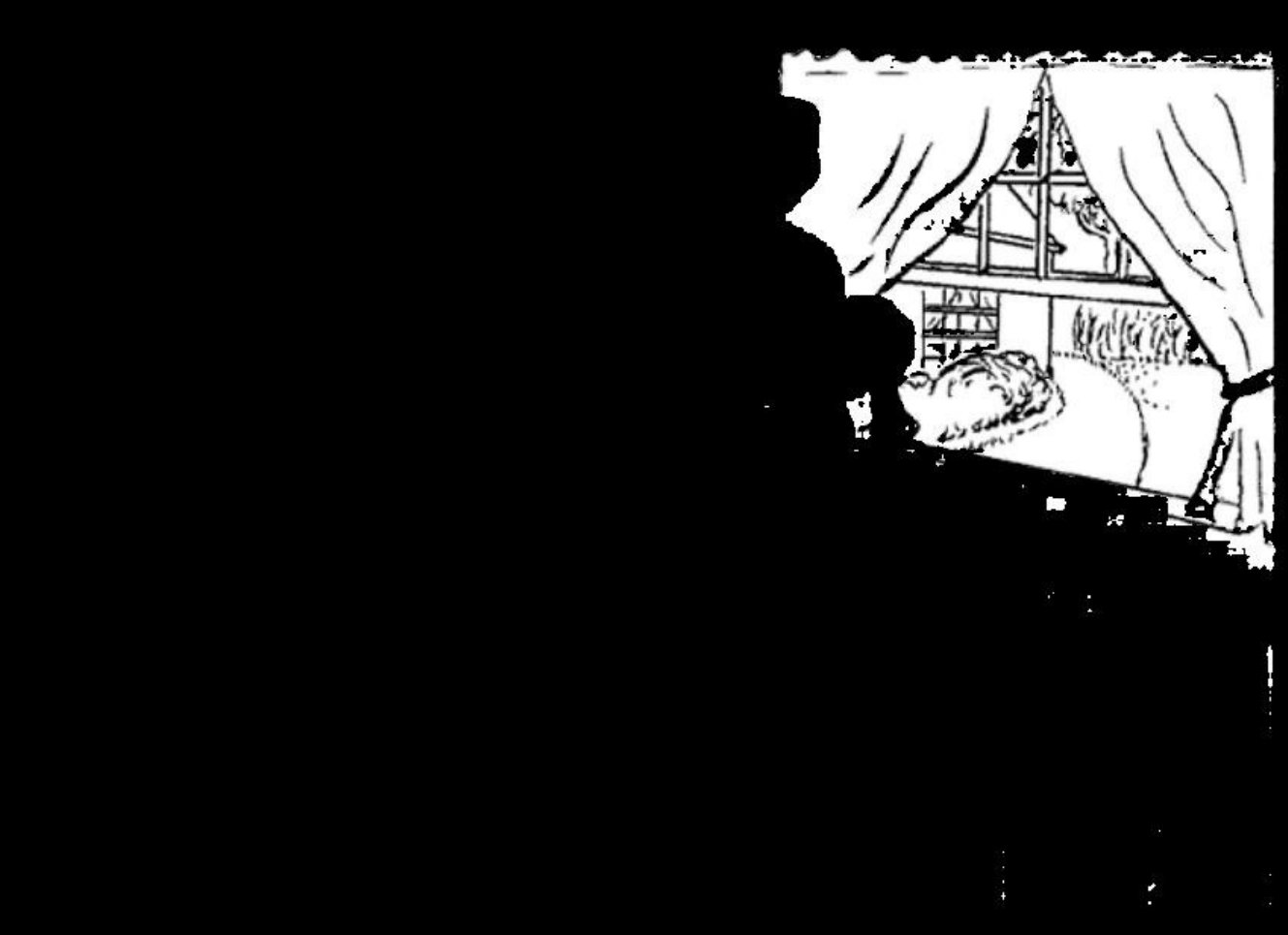}
		\caption{The ``window'' subimage from the subimage dataset.}
		\label{fig:subimage_window}
	
	\end{minipage}
	
\end{figure}

\begin{figure}[H]
    \begin{minipage}{0.45\textwidth}
	\includegraphics[width=\linewidth]{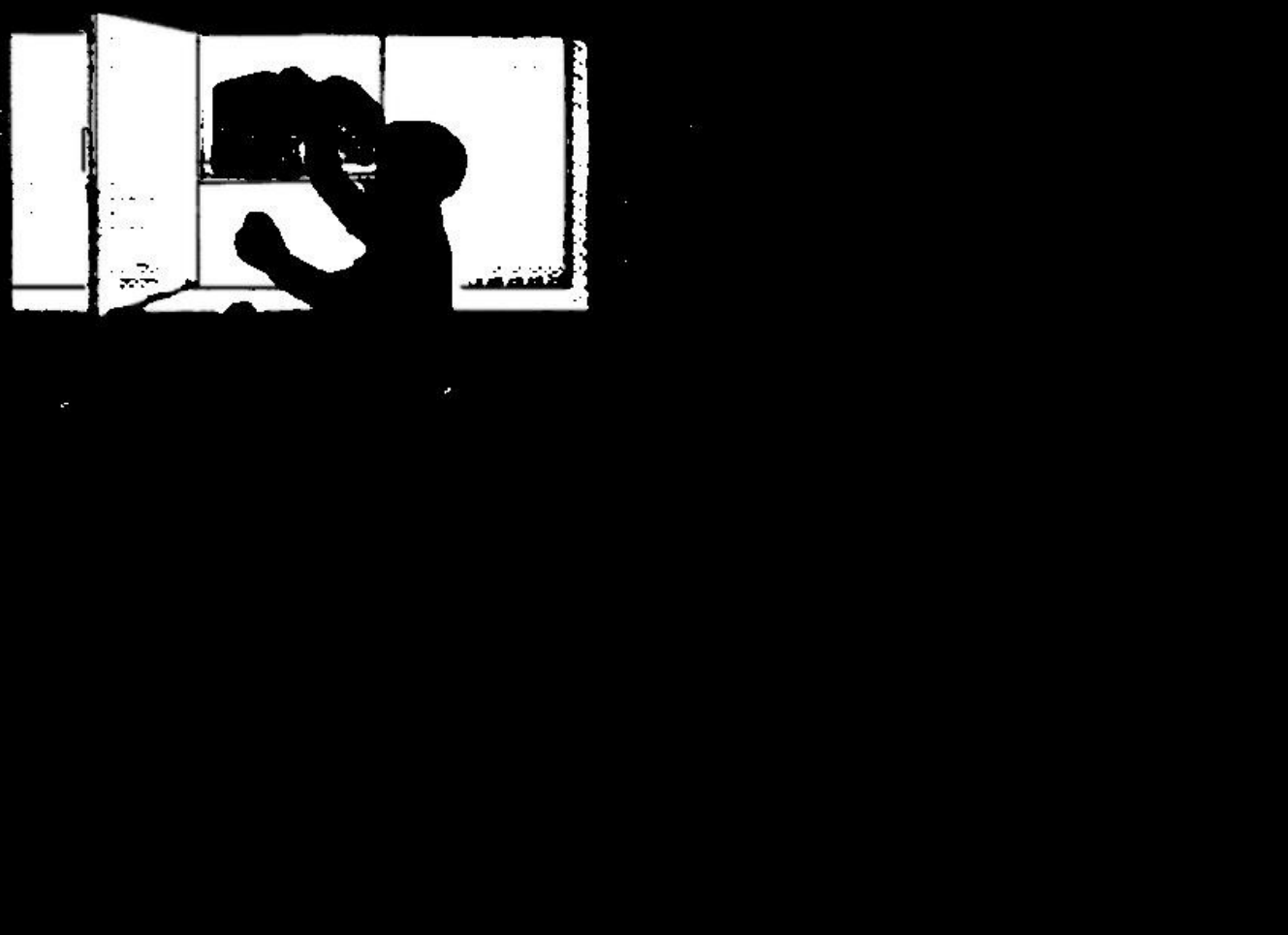}
	\caption{The ``cabinet'' subimage from the subimage dataset.}
	\label{fig:subimage_cabinet}

    \end{minipage}
\end{figure}

\begin{figure}[H]
	\centering
		\begin{minipage}{0.45\textwidth}
		\includegraphics[width=\linewidth]{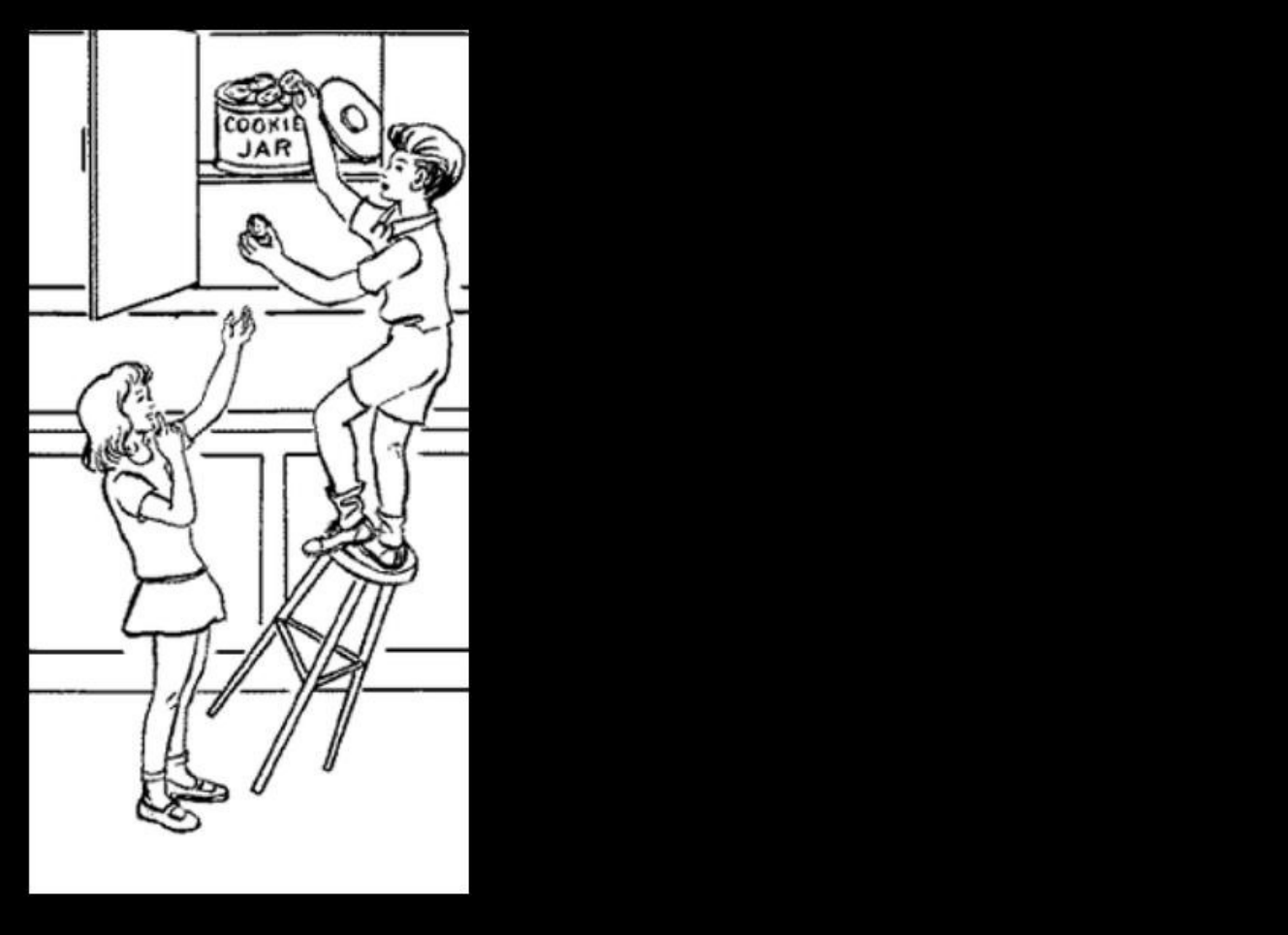}
		\caption{The ``boy girl'' subimage from the subimage dataset.}
		\label{fig:subimage_boy_girl}
	\end{minipage}
		\hfill
	\begin{minipage}{0.45\textwidth}
		\includegraphics[width=\linewidth]{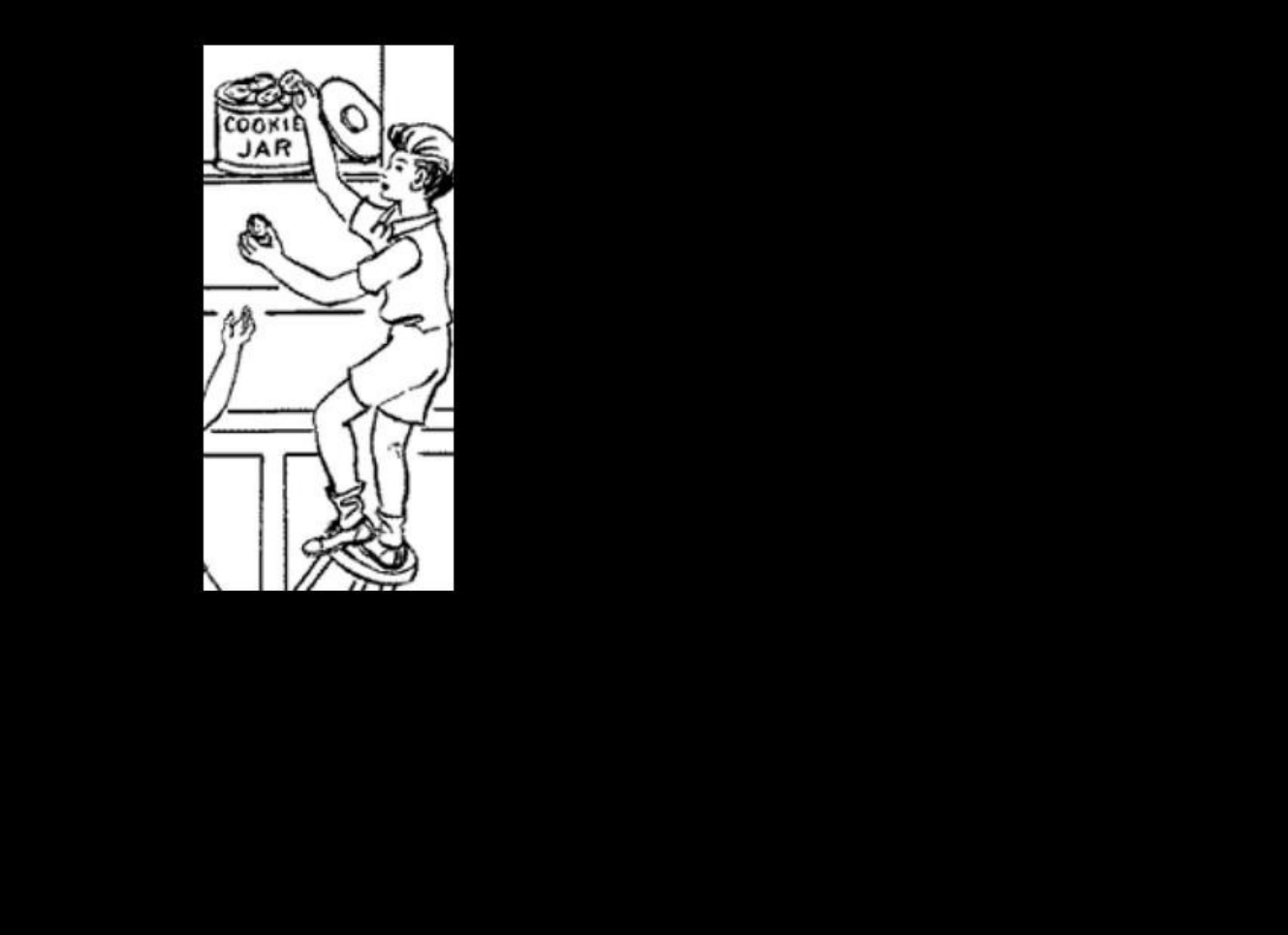}
		\caption{The ``boy cookie'' subimage from the subimage dataset.}
		\label{fig:subimage_boy_cookie}
	\end{minipage}

\end{figure}
\begin{figure}[H]
	\centering
	\begin{minipage}{0.45\textwidth}
	\includegraphics[width=\linewidth]{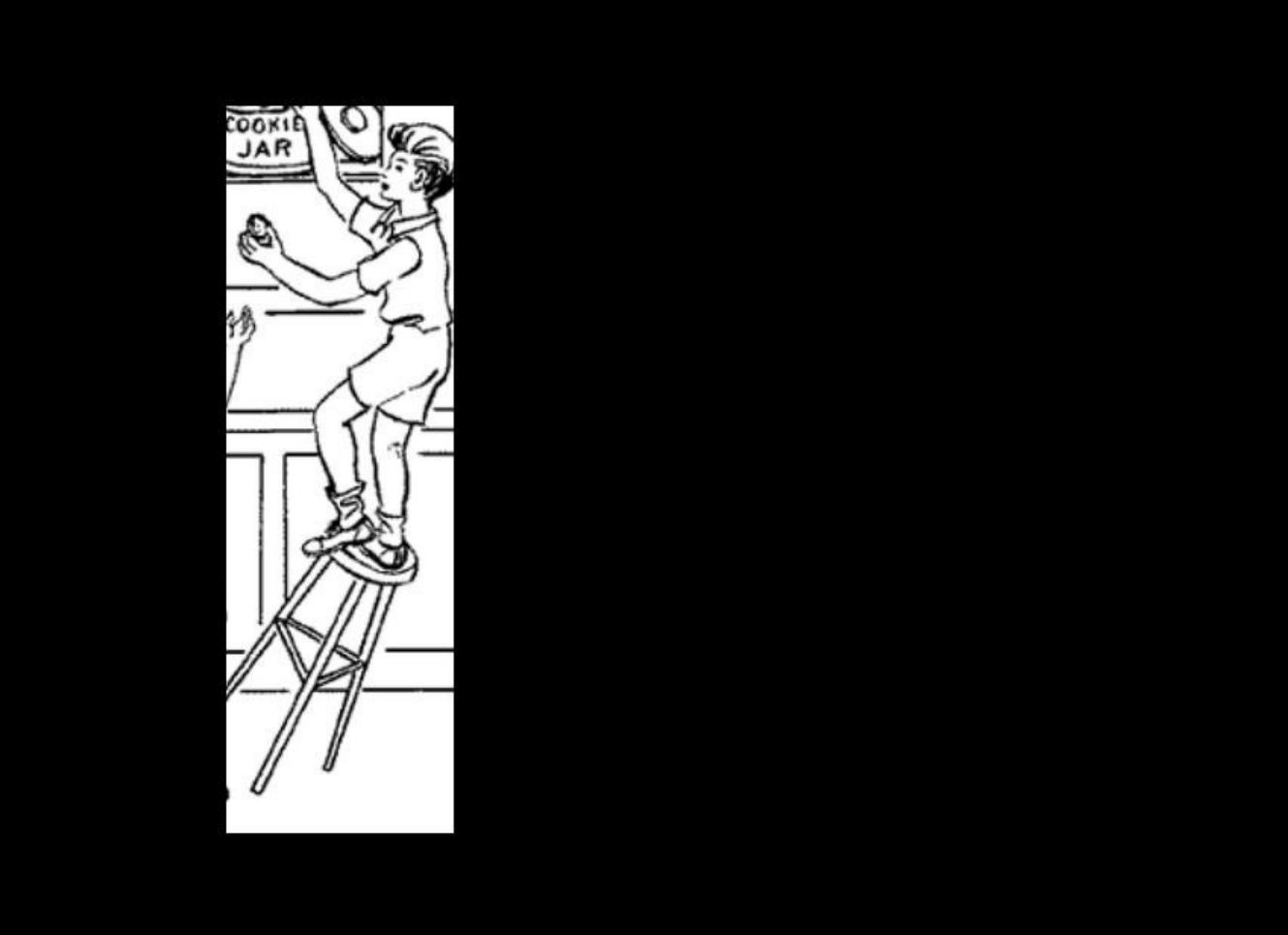}
	\caption{The ``boy stool'' subimage from the subimage dataset.}
	\label{fig:subimage_boy_stool_appendix}
\end{minipage}
	\hfill
	\begin{minipage}{0.45\textwidth}
		\includegraphics[width=\linewidth]{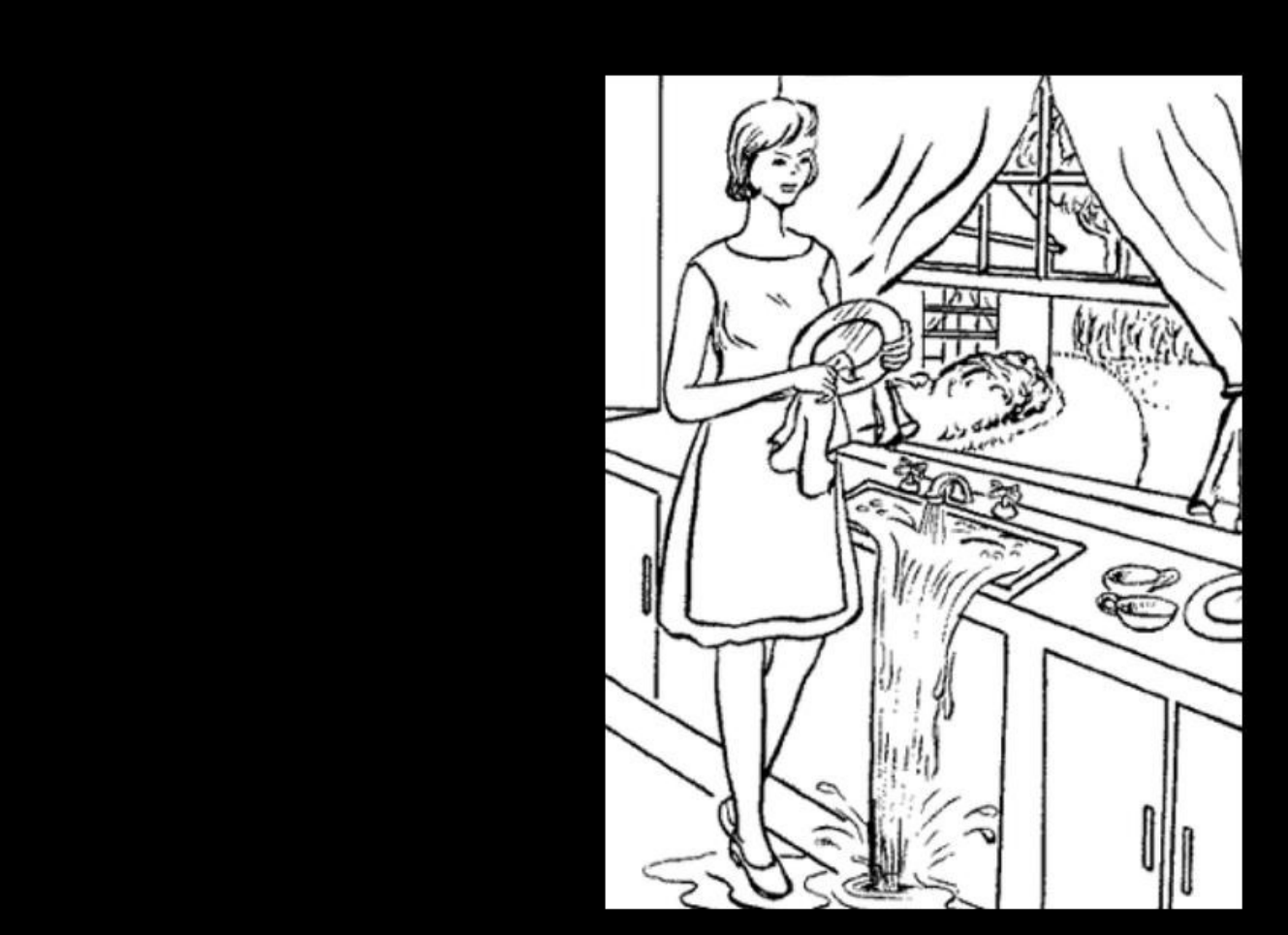}
		\caption{The ``mother cleaning'' subimage from the subimage dataset.}
		\label{fig:subimage_mother_cleaning_appendix}
	\end{minipage}

\end{figure}

\end{appendices}


\bmhead{Declarations}

\textbf{Ethics approval and consent to participate} Data collection procedures for the English dataset (the publicly available Pitt Corpus) were approved by the Institutional Review Board (IRB) of the University of Pittsburgh under the Alzheimer's and Related Dementias Study (Protocol IRG-88-061). All participants (or their legal representatives) provided informed consent in accordance with this protocol. The project was supported by grants from the National Institutes of Health (NIH), specifically AG005133 and AG03705, awarded to the University of Pittsburgh Alzheimer's Disease Research Center. For subsequent reuse and broader research studies, the dataset is also governed by the Carnegie Mellon University IRB approval (ID STUDY2022\_00000172). More information about the data can be found at \url{https://dementia.talkbank.org/access/English/Pitt.html}. The DementiaBank Pitt Corpus was used under its academic license terms, and access was granted by TalkBank.

\textbf{Consent for publication} Not applicable.

\textbf{Availability of data and materials} The DementiaBank~\cite{lanzi2023dementiabank} Pitt Corpus was used under its academic license terms, and access was granted by TalkBank. For additional details about the corpora used in this study and to request access, please refer to https://dementia.talkbank.org/access/English/Pitt.html.

\textbf{Competing interests} The authors declare that they have no competing interests.

\textbf{Funding} \textit{This research received no specific grant from any funding agency.}

\textbf{Authors' contributions} \textit{L. Mulzer: Conceptualization, Methodology, Software, Data curation, Formal analysis, Writing-original draft, Writing-review and editing, Visualization. T. Arias-Vergara: Conceptualization, Writing-review and editing. A. Maier: Conceptualization, Writing-review and editing. C. Bergler: Conceptualization, Methodology, Formal analysis, Writing-review and editing. P. A. Pérez-Toro: Conceptualization, Methodology, Data curation, Formal analysis, Writing-original draft, Writing-review and editing, Visualization.}

\bibliography{sn-bibliography}

\end{document}